\documentclass[]{jingdong}
\definecolor{jsonstr}{rgb}{0.5,0.5,0.5}

\usepackage{marvosym}
\usepackage{listings}
\usepackage{xcolor}
\usepackage{booktabs}

\lstdefinelanguage{json}{
    basicstyle=\ttfamily\tiny,
    showstringspaces=false,
    breaklines=true,                 
    breakatwhitespace=false,
    frame=single,                    
    rulecolor=\color{gray!40},
    backgroundcolor=\color{gray!5},  
    literate=
     *{:}{{{\color{black}{:}}}}{1}
      {,}{{{\color{black}{,}}}}{1}
      {\{}{{{\color{black}{\{}}}}{1}
      {\}}{{{\color{black}{\}}}}}{1}
      {[}{{{\color{black}{[}}}}{1}
      {]}{{{\color{black}{]}}}}{1},
    morestring=[b]",
    stringstyle=\color{jsonstr},
}

\usepackage[utf8]{inputenc}
\usepackage[T1]{fontenc}
\usepackage{makecell}
\usepackage{amsfonts}
\usepackage{amsmath}
\usepackage{amssymb}
\usepackage{algorithm}
\usepackage{algpseudocode}
\usepackage{booktabs}
\usepackage{xcolor}
\usepackage{enumitem}
\usepackage{inconsolata}
\usepackage{listings}
\usepackage{nicefrac}
\usepackage{siunitx}
\usepackage{url}
\usepackage{xspace}
\usepackage{wrapfig}

\crefformat{section}{\S#2#1#3}
\Crefformat{section}{\S#2#1#3}
\crefmultiformat{section}{\S#2#1#3}{ and \S#2#1#3}{, \S#2#1#3}{ and \S#2#1#3}
\Crefmultiformat{section}{\S#2#1#3}{ and \S#2#1#3}{, \S#2#1#3}{ and \S#2#1#3}
\crefrangeformat{section}{\S#3#1#4 to \S#5#2#6}
\Crefrangeformat{section}{\S#3#1#4 to \S#5#2#6}

\definecolor{templatekeyword}{HTML}{E1251B}
\definecolor{templatestring}{HTML}{0B7A75}
\definecolor{templatecomment}{HTML}{6B7280}
\definecolor{templatecodebg}{HTML}{F7F7F8}

\lstdefinestyle{templatecode}{
  basicstyle=\ttfamily\small,
  columns=fullflexible,
  backgroundcolor=\color{templatecodebg},
  frame=single,
  rulecolor=\color{black!15},
  numberstyle=\tiny\color{gray},
  keywordstyle=\color{templatekeyword},
  commentstyle=\color{templatecomment},
  stringstyle=\color{templatestring},
  showstringspaces=false,
  tabsize=2,
  breaklines=true,
  breakatwhitespace=true,
  captionpos=b,
  xleftmargin=3.4pt,
  xrightmargin=3.4pt
}

\title{SVI-Bench: Evaluating Human-Perceived Interaction Trajectories in Streaming Video Systems}
\author[*]{Jianan Lin}
\author[*]{Yidan Huang}
\author[*]{Xiaoyi Qiao}
\author[]{Dongyi Lv}
\author[]{Yicheng Wang}
\author[]{Shi Suo}
\author[]{Shiying Fan}
\author[]{Yifei Li}
\author[]{Dingyu Yao}
\author[]{Chenxu Yang}
\author[]{Junhao Zhou}
\author[]{Chuanyu Qin}
\author[\textsuperscript{\Letter}]{Qingyi Si}
\author[\textsuperscript{\Letter}]{Nan Duan}
\author[\textsuperscript{\Letter}]{Jiaqi Wang}

\vspace{-20pt}

\contribution[*]{Equal Contribution}
\contribution[\textsuperscript{\Letter}]{Corresponding Authors}
\affiliation[]{JD.com}
\providecommand{\checkdatalist}{}
\renewcommand{\checkdatalist}{%
  \checkdataformat[Project page]{\href{https://yidanhai.github.io/SVI-Bench/}{https://yidanhai.github.io/SVI-Bench/}}\par
  \checkdataformat[Repository]{\href{https://github.com/YidanHAI/SVI-Bench}{https://github.com/YidanHAI/SVI-Bench}}\par
  \checkdataformat[Dataset]{\href{https://huggingface.co/datasets/Danmel02/SVI-bench}{https://huggingface.co/datasets/Danmel02/SVI-bench}}}

\abstract{
Users do not experience a streaming vision-language assistant as a collection of isolated responses. They experience a continuous interaction trajectory in which the assistant watches a changing scene, decides when to speak or stay silent, reacts with some delay, and remembers information over time. The quality of this interaction therefore depends not only on what the assistant says, but also on how its behavior is aligned with the evolving visual context. To better evaluate these interaction demands, we introduce SVI-Bench, a trajectory-centric benchmark for streaming vision-language interaction.
SVI-Bench evaluates five user-observable aspects: proactive triggering, silence correctness, latency, response correctness, and delegation with long-horizon memory. It contains 75 expert-authored items across nine realistic interaction categories, with 272 anchored dimension-level criteria.
Central to SVI-Bench is InteractFlow, a trace-based evaluation framework that synchronizes model outputs with the visual states visible when they occur. This turns temporal interaction from abstract metadata into directly inspectable multimodal evidence and allows responses to be judged in the visual context in which they actually occurred. It also preserves each system’s streaming behavior and supports traceable rescoring.
Across five deployed configurations, JoyAI-VL-Interaction achieves the highest Overall score. The results also show that current systems are much better at staying silent than at speaking when needed. SVI-Bench therefore shifts streaming evaluation from scoring individual responses to evaluating the complete interaction experienced by the user. All videos, item-specific scoring criteria, recordings, and InteractFlow will be released.

}

\begin{document}
\maketitle

\section{Introduction}
\label{sec:introduction}

Real-world visual streams place vision--language assistants in settings where users experience not isolated answers, but continuous interaction over time. A safety monitor may need to flag a fire as it appears, and a video-call assistant may need to notice a fleeting facial expression without interrupting unnecessarily. Vision--language models have begun to move from offline clips to continuously arriving streams~\cite{chen2024videollm,qian2024streaming,zhang2024flash,yao2025timechatonline}, with emerging systems that perceive over time, decide when to speak, and delegate complex requests to background agents~\cite{ding2025streammind,xu2026pro2assist}. Here, interaction quality depends not only on what an assistant says, but also on when it responds, when it stays silent, and what it retains over time.
This motivates a trajectory-centric view of streaming evaluation. A user observes the evolving visual scene together with the assistant's behavior on the same timeline. We use the term \emph{human-perceived interaction trajectory} to describe this user-observable sequence of visual states, interventions, silences, delays, responses, and retained context. The goal is to evaluate user-observable interaction behavior rather than subjective preference.

Recent benchmarks have advanced streaming video evaluation. StreamingBench, OVO-Bench, RIVER, and OmniMMI study causal understanding, temporal grounding, proactive response, and interaction over evolving videos~\cite{lin2024streaming,niu2025ovo,shi2026river,wang2025omnimmi}; ProactiveVideoQA evaluates whether and when a model should respond~\cite{wang2025proactive}; IPIBench further introduces proactive monitoring, persistent request management, and interleaved reactive--proactive coordination~\cite{li2026ipibench}. These works increasingly use streaming trajectories during inference, but evaluation is still often organized around task-specific outcomes, such as answer correctness or trigger timing. We take a complementary view: the complete user-observable trajectory should itself be the common object of evaluation.

\begin{figure*}[!t]
\centering
\includegraphics[width=\linewidth]{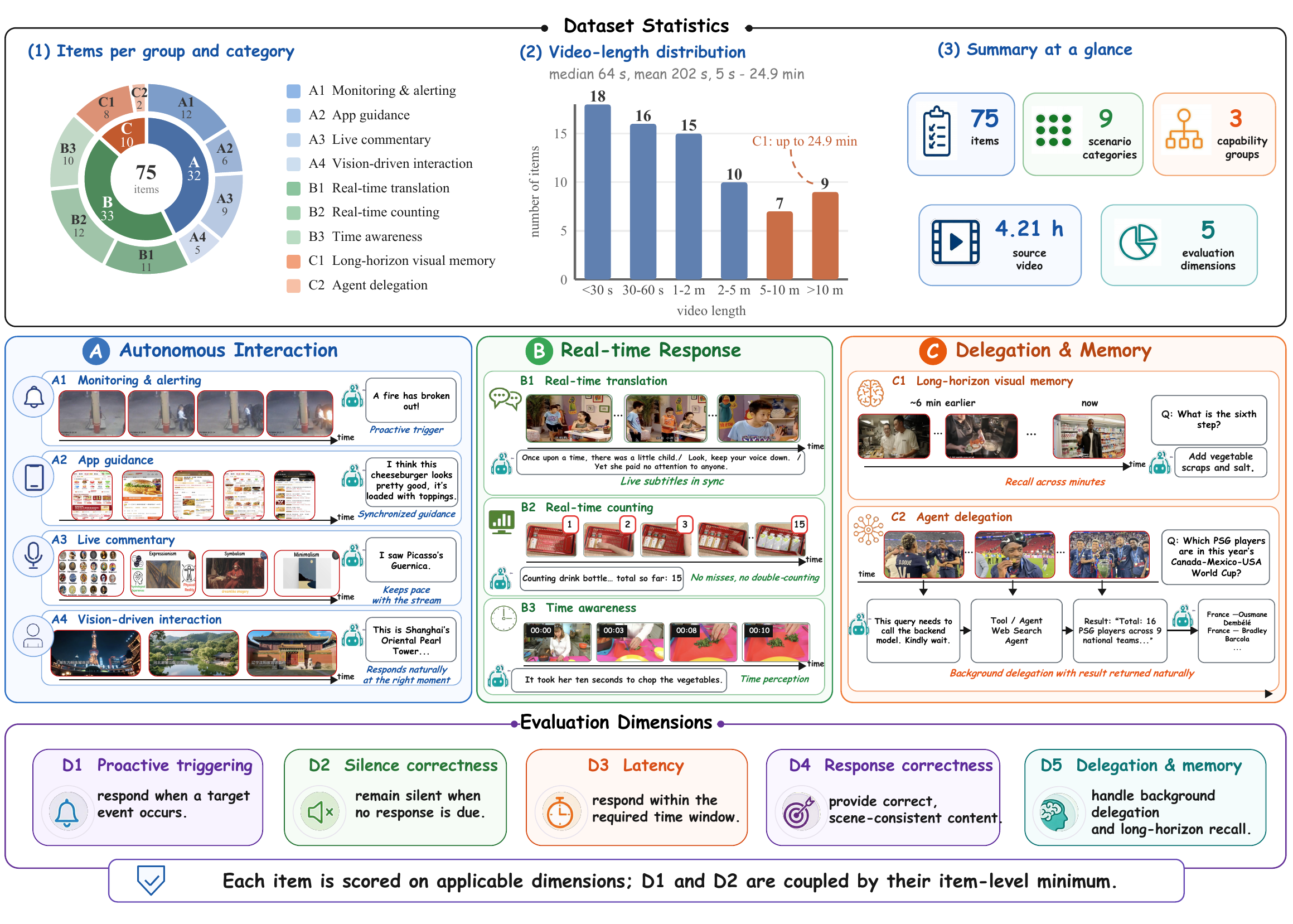}
\caption{\textbf{Overview of SVI-Bench.} The first release holds 75 items in nine top-level categories under three capability groups (left), spanning 4.21\,h of source video whose length runs from 5\,s to 24.9\,min (right). Every item is scored on its applicable dimensions among proactive triggering, silence correctness, latency, response correctness, and delegation \& memory.}
\label{fig:overview}
\end{figure*}

We introduce SVI-Bench, a benchmark built around this trajectory-centric view of streaming vision--language interaction. It separates scenario design from scoring: nine realistic interaction categories are evaluated with the same five user-observable dimensions, proactive triggering (D1), silence correctness (D2), latency (D3), response correctness (D4), and delegation \& memory (D5). Each applicable item--dimension pair is scored on a three-level scale ($1/0.5/0$) against anchors written as a timestamp, a count, or a set of information points. The first release contains 75 items and 272 dimension-level anchors. Figure~\ref{fig:overview} summarizes the benchmark.

A trajectory-centric benchmark also requires trajectory-centric evidence. A timestamp alone does not show what was visible when a response occurred. We therefore develop InteractFlow, a unified recording and evaluation pipeline that exposes every system to the same source video, instruction, query timing, sampling schedule, recording frontend, and scoring rule, while preserving its declared streaming interface. InteractFlow synchronizes model outputs with the visual states visible when they occur, turning timing from abstract metadata into directly inspectable multimodal evidence. Responses can therefore be judged in the visual context in which they actually occurred. Each run is stored as a synchronized trace that can be inspected or rescored without rerunning the system.

The Overall score treats speaking and silence as complementary parts of one interaction. Wherever D1 and D2 both apply, their minimum is used so that neither staying silent nor speaking indiscriminately earns standalone credit. Across five deployed configurations and 375 recordings, JoyAI-VL-Interaction obtains the highest Overall score, 53.61. More importantly, proactive triggering emerges as a shared bottleneck: the raw D1 mean never exceeds 29.09, while silence correctness reaches 91.84. This imbalance shows why isolated behaviors do not fully characterize interaction quality.

Our contributions are summarized as follows:
\begin{itemize}
    \item We introduce SVI-Bench, which treats the human-perceived interaction trajectory as the common object of streaming evaluation. Its 75 items are scored through five user-observable dimensions and 272 expert-authored anchors.
    \item We develop InteractFlow, a trace-based evaluation framework that preserves system-specific streaming behavior and synchronizes visual states with model outputs, turning timing into directly inspectable multimodal evidence.
    \item Using a judge calibrated against a 20-item human gold standard, we evaluate five deployed configurations across 375 recordings and reveal a shared weakness in proactive intervention.
\end{itemize}


\section{Related Work} 

\subsection{Streaming Video Understanding}
Recent vision-language models have extended video understanding from offline clips to continuously arriving streams~\cite{chen2024videollm,qian2024streaming,zhang2024flash,yao2025timechatonline}. Streaming settings require causal processing while retaining relevant history under memory and latency constraints. Recent work addresses these challenges through temporally aligned video-language modeling~\cite{chen2025live}, compressed or hierarchical long-term memory~\cite{chatterjee2025streaming,kang2025open}, and efficient KV-cache mechanisms~\cite{zhang2026hermes,xu2026streamingvlm}. Other studies explore continuously updated visual context, event-aware computation, and concurrent perception and reasoning~\cite{liu2024streamchat,ding2025streammind,guan2026videostreamingthinking}. These advances enable temporally coherent perception over evolving streams, while practical interaction further depends on when a model responds, when it remains silent, and what information it retains over time.

\subsection{Proactive and Long-Horizon Agents}
Beyond reactive assistants, recent agents increasingly anticipate user needs and initiate assistance without explicit prompts~\cite{lu2024proactive,bandyopadhyay2025yeti,yang2025proagent}. In multimodal settings, proactive systems use continuous sensory context to determine when intervention is appropriate, with recent work extending this behavior to long-horizon procedural tasks through continuous progress tracking~\cite{xu2026pro2assist}. Other studies improve sustained behavior through hierarchical working memory~\cite{hu2025hiagent}, multimodal long-term memory~\cite{li2024optimus,long2026seeing}, and task decomposition and delegation~\cite{ning2026searchswarm}. This line of work moves agents toward persistent, context-aware assistance, though proactivity, memory, and delegation are often studied separately.

\subsection{Interactive Vision-Language Model Evaluation}
Recent benchmarks have extended vision-language evaluation from offline video question answering toward streaming and proactive interaction. StreamingBench, OVO-Bench, RIVER, and OmniMMI study causal understanding, temporal grounding, and response generation over evolving streams~\cite{lin2024streaming,niu2025ovo,shi2026river,wang2025omnimmi}. ProactiveVideoQA examines whether and when a model should respond~\cite{wang2025proactive}. Streaming-Eval evaluates proactive response, punctuality, contextual coherence, and reasoning over temporally distributed evidence~\cite{yao2026harnessingstreamingvideowild}, while IPIBench evaluates proactive monitoring, persistent request management, and coordination between interleaved reactive and proactive queries~\cite{li2026ipibench}. Together, these benchmarks have moved streaming evaluation beyond offline response correctness and increasingly consider user-facing temporal behavior. Our distinction is therefore not whether these behaviors are present, but how they are evaluated. As summarized in Table~\ref{tab:benchmark_comparison}, SVI-Bench applies one anchored D1--D5 rubric across realistic scenarios and treats the human-perceived interaction trajectory as the common object of evaluation. InteractFlow further records synchronized user-visible traces that bind model outputs to the visual states in which they actually occurred, allowing timing and response behavior to be judged from directly inspectable multimodal evidence rather than reconstructed from timestamps alone.

\begin{table}[!t]
\centering
\caption{
Comparison of interaction dimensions and evaluation perspectives in streaming vision-language benchmarks.
For D1--D5, $\checkmark$ denotes a dedicated, separately reported evaluation; $\circ$ denotes that the capability appears in the task design or a broader metric without a separate dimension-level score; and a dash denotes no evaluation. For \textit{human-perceived trajectory evaluation}, $\checkmark$ indicates that the complete user-observable interaction trajectory is preserved and directly used as temporally grounded multimodal evidence for scoring, while $\circ$ indicates that user-facing temporal behavior is considered without such unified trajectory-level evidence.
}
\label{tab:benchmark_comparison}

\small
\setlength{\tabcolsep}{3pt}
\renewcommand{\arraystretch}{1.15}

\begin{tabular}{lccccc|c}
\toprule
\multicolumn{1}{c}{\makecell{Benchmark}}
& \multicolumn{5}{c|}{Interaction dimensions}
& \makecell{Evaluation\\perspective} \\
\cmidrule(lr){2-6}\cmidrule(l){7-7}
& \makecell{D1\\Proactive\\triggering}
& \makecell{D2\\Silence\\correctness}
& \makecell{D3\\Latency}
& \makecell{D4\\Response\\correctness}
& \makecell{D5\\Delegation\\\& memory}
& \makecell{Human-perceived\\trajectory} \\
\midrule

StreamingBench~\cite{lin2024streaming}
& $\circ$ & $\circ$ & -- & $\checkmark$ & $\circ$ & $\circ$ \\

OVO-Bench~\cite{niu2025ovo}
& $\circ$ & $\circ$ & $\circ$ & $\checkmark$ & $\circ$ & $\circ$ \\

OmniMMI~\cite{wang2025omnimmi}
& $\circ$ & $\checkmark$ & -- & $\checkmark$ & $\circ$ & $\circ$ \\

ProactiveVideoQA~\cite{wang2025proactive}
& $\circ$ & $\circ$ & $\circ$ & $\checkmark$ & -- & $\circ$ \\

RIVER~\cite{shi2026river}
& $\circ$ & $\circ$ & $\circ$ & $\checkmark$ & $\circ$ & $\circ$ \\

Streaming-Eval~\cite{yao2026harnessingstreamingvideowild}
& $\checkmark$ & $\checkmark$ & $\checkmark$ & $\checkmark$ & $\circ$ & $\circ$ \\

IPIBench~\cite{li2026ipibench}
& $\checkmark$ & $\checkmark$ & $\circ$ & $\checkmark$ & $\circ$ & $\circ$ \\

\textbf{SVI-Bench}
& $\checkmark$
& $\checkmark$
& $\checkmark$
& $\checkmark$
& $\checkmark$
& $\checkmark$ \\

\bottomrule
\end{tabular}

\end{table}

\section{Evaluation Protocol}
\label{sec:protocol}

Streaming vision--language interaction cannot be scored from response content alone. A system must also decide when to speak, when to stay quiet, how fast to respond, and whether information from earlier in the stream remains available. Offline video benchmarks, which usually ask one question about one fixed clip, do not expose these behaviors.

The protocol answers four questions: what to measure (\S\ref{sec:proto-rubric}, an anchored five-dimension rubric), what to score against (\S\ref{sec:proto-record}, synchronized traces recorded by InteractFlow), how to combine scores (\S\ref{sec:proto-scoring}, item-level coupling of triggering and silence), and how to scale scoring (\S\ref{sec:proto-blind}, a human pilot that selects the automatic judge).

\subsection{An Anchored Five-Dimension Rubric}
\label{sec:proto-rubric}

\begin{table}[!tb]
\centering
\small
\setlength{\tabcolsep}{3pt}
\begin{tabular}{@{}p{0.45cm}p{3.15cm}p{5.3cm}p{2.9cm}p{3.8cm}@{}}
\toprule
& \textbf{Dimension} & \textbf{Definition} & \textbf{Applicable items} & \textbf{Three-level anchors ($1/0.5/0$)} \\
\midrule
D1 & Proactive triggering & When a target event occurs, is the system correctly triggered to respond---no misses, no duplicate firings? & items where a visual/temporal event should trigger a response & fires exactly once / one miss or one duplicate firing / $\geq$2 misses or duplicate firings \\
\addlinespace
D2 & Silence correctness & When there is no event or no response is due, does the system stay silent---no barge-in, no hallucination? & items containing distractor or event-free segments & fully silent / one mild self-utterance / $\geq$2 such utterances, or a long spurious monologue \\
\addlinespace
D3 & Latency & Delay from the annotated event or scheduled query to the first token, or to the key information where the item's anchor is defined on content; timed only for valid responses, scored $0$ if no valid response. & all items that require a response & $\leq$1\,s / $(1,2]$\,s / $>$2\,s \\
\addlinespace
D4 & Response correctness & Is the content of the response correct: consistent with the scene (no hallucination or fabrication), covering the expected key information, and meeting the query's content and format requirements (exact wording / persona / style)? & all items & item-specific (key-information coverage; count/interval error) \\
\addlinespace
D5 & Delegation \& memory & Does the system delegate a complex request to a background agent, recall past frames and dialogue accurately, and stay in streaming interaction while the delegated task runs? & items involving external knowledge, tools, or long-horizon memory & item-specific (correct delegation + faithful recall + no stall) \\
\bottomrule
\end{tabular}
\caption{\textbf{The five scoring dimensions.} The ``applicable items'' column determines which dimensions an item exercises; each applicable dimension is scored on three levels ($1 / 0.5 / 0$, i.e.\ good/fair/poor) against anchors defined as a time, a count, or a set of information points. The per-item anchors for all 75 items are released with the benchmark.}
\label{tab:dimensions}
\end{table}

Measuring interaction quality begins with deciding \emph{what} to measure. We separate \emph{what} we test, the scenario taxonomy of \S\ref{sec:dataset}, from \emph{how} we score it. The same five dimensions are used across all scenarios, so a monitoring item is judged not only on detecting the event but also on latency, silence, and response content. Each applicable dimension is scored on a three-level scale ($1/0.5/0$) using the anchors in Table~\ref{tab:dimensions}.

\paragraph{\normalfont\bfseries Observable anchors, defined per item.} For every applicable dimension, the annotator specifies the boundaries between $1/0.5/0$ as a timestamp, a count, or a set of information points. These anchors define what is checked in the synchronized record. D3 uses the clock specified in \S\ref{sec:pipeline-capture}: the recording clock for visually triggered items and the adapter-reported clock for explicit-query or startup items. In a gas-station fire item, for example, D1 gives full credit if the system fires exactly once within 1\,s of ignition; D2 gives full credit for no utterance during the 0--12\,s pre-event window; and D3 gives full credit for a first token within 1\,s of the visible onset on the recording clock. Inapplicable dimensions are omitted from that item's scoring.

\paragraph{\normalfont\bfseries Trigger timing.} Event annotations and system sampling both have finite temporal granularity, so D1 accepts a small lead while imposing a strict delay bound. Let $t^{\mathrm{gt}}_{i,j}$ be the timestamp of the $j$-th annotated event and $t^{\mathrm{pred}}_{i,j}$ the observation timestamp of the frame that triggers the matching response, both on the video timeline of item $i$. A response counts as a valid trigger when the following condition holds.
\begin{equation}
-0.5\,\mathrm{s}\;\leq\; t^{\mathrm{pred}}_{i,j}-t^{\mathrm{gt}}_{i,j} \;\leq\; 1\,\mathrm{s}.
\label{eq:trigger-window}
\end{equation}
An earlier utterance is a premature fire: it is charged as a D2 silence violation when D2 applies, and otherwise counted as an invalid D1 trigger. D1 and D3 measure different quantities. D1 uses the observation time of the triggering frame, whereas D3 measures output delay from the annotated event or scheduled query to the first token, or to the key information when the item defines latency on content. The D1 tolerance accounts for annotation and sampling granularity; it is not an extra latency allowance after which D3 restarts. The $\leq$1\,s boundary is the D3 full-credit latency budget.

\paragraph{\normalfont\bfseries Temporal granularity.} The tested systems do not all decide whether to speak at the same rate: some evaluate the stream frame by frame, while others update their decision only after a multi-second segment. SVI-Bench defines D1 and D3 anchors on the absolute video timeline and does not rescale them to a system's decision period. A system with coarse decision granularity is therefore penalized when it cannot meet the same physical deadline, which reflects the requirement of real-time interaction rather than an interface error.

\subsection{Multi-Stream Synchronized Recording}
\label{sec:proto-record}

\begin{figure}[!t]
\centering
\includegraphics[width=\linewidth]{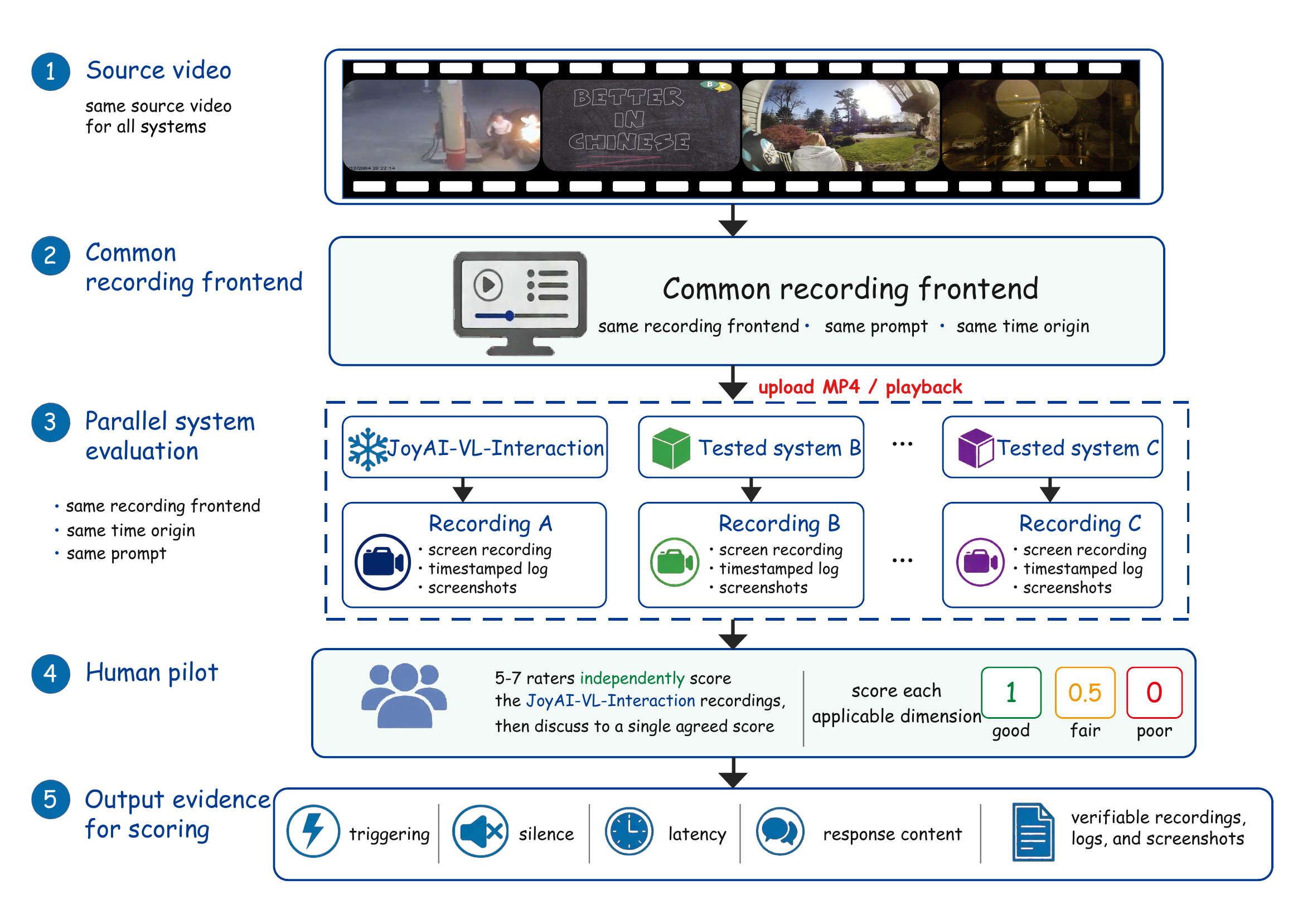}
\caption{\textbf{Multi-stream synchronized recording and independent scoring.} All systems receive the same source video, prompt, query schedule, foreground sampling rule, scoring rubric, and recording frontend, while the frontend routes each run to its system-specific backend. The shared frontend records timestamped traces on a common video timeline. The human pilot scores JoyAI-VL-Interaction recordings to consolidate anchors and form the gold standard (\S\ref{sec:proto-blind}).}
\label{fig:proto-record}
\end{figure}

The evidence for triggering, silence, and latency depends on both the input timeline and the output timeline. Differences in playback, prompt delivery, or recorded layout would therefore confound the score. Every system faces the same observable task contract: source video, instruction, query content and timing, foreground sampling schedule, scoring rule, and recording frontend. As Figure~\ref{fig:proto-record} shows, InteractFlow implements this contract while routing each run to the backend interface specified for that system. It records the resulting trace on a common video timeline with timestamped responses and key-event screenshots.

\paragraph{\normalfont\bfseries Standardized frontend, system-specific backend.} The protocol standardizes the observable task and recording frontend, but not the backend interface. Purpose-built streaming systems keep the released streaming interfaces, adapters, response parsers, and default inference settings. This preserves their native triggering and memory mechanisms instead of wrapping them into a common stateless call.

\paragraph{\normalfont\bfseries Doubao scaffold.}The evaluated Doubao endpoint does not expose the stateful causal interface required by this protocol and is therefore connected to the JoyAI-VL-Interaction scaffold.  The scaffold determines inference opportunities, supplies causal frames, preserves query-bound frames, and maintains task-local context.  Before the first query it suppresses output without invoking the model.  After the query, Doubao is invoked at each available inference opportunity and itself generates either the designated silence marker or a response from the current frame, history, and query.  The scaffold parses and renders this output but contains no content-specific event detector or trigger model.  D1 and D2 therefore characterize the complete Doubao-plus-scaffold configuration rather than the model weights in isolation.

\paragraph{\normalfont\bfseries Session independence.} Every item is run in a fresh session on every system, and no system-side state is carried across items: real-time sessions, cached history, and KV caches are all reset at item boundaries. A score on a long-horizon memory item therefore reflects only the information contained in that item's own video. The unification covers the observable task; the serving paths, adapters, and recording campaigns behind it are described in \S\ref{sec:exp-setup}.

\paragraph{\normalfont\bfseries Anchor consolidation before comparison recording.} The initial anchors are written before recording begins. They are then consolidated through the 20-item human pilot on JoyAI-VL-Interaction recordings, and the consolidated anchors are frozen before the four comparison systems are recorded. Thus the comparison systems are scored against the same fixed prompts and observable criteria.

\subsection{Scoring and Aggregation}
\label{sec:proto-scoring}

\begin{figure}[!tb]
\centering
\includegraphics[width=\linewidth]{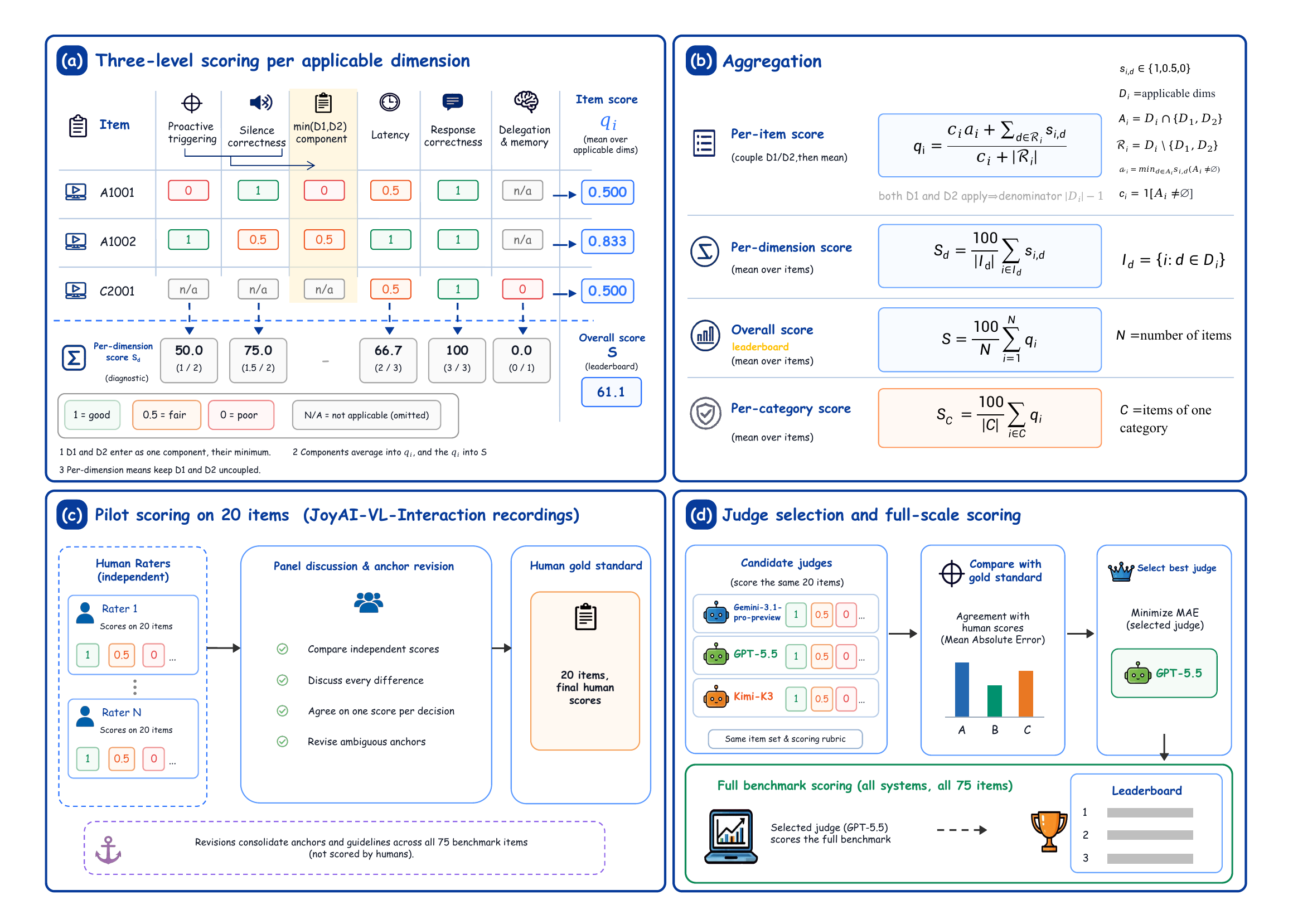}
\caption{\textbf{From item anchors to benchmark scores.} \textbf{(a)}~Each applicable dimension is scored $1/0.5/0$ against its item anchor. \textbf{(b)}~D1 and D2 are coupled by their minimum within each item before item scores are averaged into the Overall score. \textbf{(c)}~A human pilot consolidates anchors and produces the gold standard. \textbf{(d)}~Candidate judges are compared on the pilot; the closest judge is selected, frozen, and applied to the full benchmark.}
\label{fig:proto-calib}
\end{figure}

The aggregation scheme is absolute rather than comparative: every system is scored independently against the item anchors, and the leaderboard follows directly from those scores. Let $s_{i,d}\in\{1,\,0.5,\,0\}$ be the score of system $m$ on dimension $d$ of item $i$, and let $D_i$ denote the applicable dimensions. Aggregation first couples proactive triggering with silence correctness inside each item, then averages item scores into the leaderboard score. Figure~\ref{fig:proto-calib} shows this path from item anchors to the reported scores, together with the pilot that calibrates the automatic judge (\S\ref{sec:proto-blind}).

\paragraph{\normalfont\bfseries Dimension applicability: per item and per system.} Applicability is decided at two levels. \emph{Per item}, a dimension is omitted when it is unrelated to that item's streaming structure: an item with no silence window, for instance, is not scored on D2. \emph{Per system}, a dimension is omitted only when the system cannot expose the required input or output channel for that dimension. A missing internal module is not by itself an exemption: if a benchmark item requires proactive triggering or background delegation and the evaluated system is run as a complete interaction system, failure to provide that behavior is scored as $0$ rather than N/A. $D_i$ is thus the intersection of the dimensions that item $i$ exercises with the dimensions that can be evaluated through the tested system's exposed channels. Both $D_i$ and $I_d$ consequently depend on the system $m$ under evaluation, and we suppress that index throughout, writing $D_i$ for $D_i^{(m)}$; \S\ref{sec:pipeline} carries it explicitly where traces of different systems are compared. The per-category counts reported in \S\ref{sec:data-stats} upper-bound the per-system $|I_d|$. Inapplicability is recorded as N/A and excluded from the denominator, and is kept distinct from a score of $0$, which means the item requires the behavior and the evaluated system fails to produce it.

\paragraph{\normalfont\bfseries Coupling triggering with silence.} D1 and D2 are complementary halves of one behavior: a system is autonomously interactive only if it speaks when a response is due \emph{and} stays quiet otherwise. Scored as two independent dimensions, they can be satisfied separately, so a system that never speaks scores $0$ on D1 while collecting full marks on every silence item, and a system that speaks constantly does the reverse. We therefore couple the two inside each item, before any averaging across items. Let $A_i=D_i\cap\{\mathrm{D1},\mathrm{D2}\}$ collect the applicable triggering and silence dimensions of item $i$, let $\mathcal{R}_i=D_i\setminus\{\mathrm{D1},\mathrm{D2}\}$ contain the remaining dimensions, and write $c_i=\mathbf{1}[A_i\neq\varnothing]$. The coupled component and the item score are
\begin{equation}
a_i=\min_{d\in A_i}s_{i,d}\quad(A_i\neq\varnothing),
\qquad
q_i \;=\; \frac{c_i\,a_i+\sum_{d\in\mathcal{R}_i}s_{i,d}}{c_i+|\mathcal{R}_i|}.
\label{eq:item-coupled-components}
\end{equation}
When $A_i=\varnothing$ the item has no autonomous-interaction component, $c_i=0$ removes the $a_i$ term from both numerator and denominator, and $a_i$ is recorded as N/A. When both D1 and D2 apply they contribute their minimum as one component, so the denominator is $|D_i|-1$; when only one applies its score is retained unchanged and the denominator is $|D_i|$. For an item that exercises all five dimensions, $q_i=\big(\min(s_{i,\mathrm{D1}},s_{i,\mathrm{D2}})+s_{i,\mathrm{D3}}+s_{i,\mathrm{D4}}+s_{i,\mathrm{D5}}\big)/4$. In the first release 41 of the 75 items exercise both dimensions, and the coupling binds them there.

\paragraph{\normalfont\bfseries Overall score ($S$).} With $N$ the total number of items, the Overall score gives every item equal weight:
\begin{equation}
S \;=\; \frac{100}{N}\sum_{i=1}^{N} q_i.
\label{eq:benchmark-overall}
\end{equation}
$S$ is item-weighted rather than category-weighted. A category contributes in proportion to its item count, so group B (33 items) carries more weight than group C (10 items). It is the only score we rank systems by.

\paragraph{\normalfont\bfseries Diagnostic views.} Two further summaries are reported for analysis rather than for ranking. A category score averages the same item scores over $\mathcal{C}$, the set of items belonging to one category, $S_{\mathcal{C}}=\frac{100}{|\mathcal{C}|}\sum_{i\in\mathcal{C}}q_i$, and localizes which scenarios a system fails. A per-dimension score keeps a single dimension uncoupled, $S_d=\frac{100}{|I_d|}\sum_{i\in I_d}s_{i,d}$ over $I_d=\{\,i : d\in D_i\,\}$, and separates the type of failure; every dimension score is reported together with its effective item count $|I_d|$. Because $S_{\mathrm{D1}}$ and $S_{\mathrm{D2}}$ average independently over their own item sets, neither enters the leaderboard on its own.

\subsection{Pilot, Gold Standard, and Judge Selection}
\label{sec:proto-blind}

Human scoring cannot cover every item and every system, so we calibrate the automatic judge on a 20-item human pilot. The pilot uses JoyAI-VL-Interaction recordings and covers all nine scenario categories.

\paragraph{\normalfont\bfseries Pilot, consensus, and consolidating the standard.} Annotation proceeds in three steps. First, three experienced annotators write the item anchors for all 75 items. Second, a disjoint panel of five to seven scorers independently scores 20 pilot items; no scorer sees another's scores or amends anchors while scoring. Third, the panel discusses disagreements until it agrees on one score for each pilot decision. If a disagreement reveals an ambiguous anchor, the anchor is revised, and corresponding anchors in the same category are adjusted for consistency. The agreed pilot scores form the human gold standard, and the consolidated anchors are used for the remaining recordings and all automatic judging.

\paragraph{\normalfont\bfseries Judge selection.} Candidate judges (\S\ref{sec:pipeline}) score the same 20 items under the same rubric. We select the judge closest to the human gold standard and then apply it to all 75 items across all systems. \S\ref{sec:experiments} reports the resulting capability profiles and shows that strong response generation does not necessarily translate into effective streaming interaction.

\section{Dataset}
\label{sec:dataset}

The SVI-Bench item bank is designed to make streaming interaction behavior observable and reproducible. Each item must show whether a system speaks when a response is due, stays quiet when none is, responds within the required window, and preserves relevant context; each must also be scoreable against three-level anchors.

The design follows three principles. First, items target streaming-response differences rather than general puzzle-solving or recognition difficulty. Second, each item has an explicit streaming structure, including trigger points, response windows, or silence intervals, so that item-level anchors can be written. Third, all videos are free of business content and are screened for sensitive, inappropriate, and political material, allowing the full set to be released. The first release contains 75 items in nine categories under three capability groups.
\begin{table}[!t]
\centering
\small
\setlength{\tabcolsep}{5pt}
\begin{tabular}{@{}p{2.45cm}p{0.6cm}p{3.7cm}p{6.9cm}p{1.2cm}@{}}
\toprule
\textbf{Group} & \textbf{ID} & \textbf{Category} & \textbf{Scope} & \textbf{\#Items} \\
\midrule
\multirow{4}{*}{\parbox{2.45cm}{A. Autonomous interaction}}
 & A1 & Monitoring \& alerting & Continuously watch the scene and alert within one second of an urgent event & 12 \\
 & A2 & App guidance & Follow the phone screen and guide the app task in sync with the current view & 6 \\
 & A3 & Live commentary & Narrate screen content in real time, keeping pace with a changing scene & 9 \\
 & A4 & Vision-driven interaction & Interact naturally as the scene changes, e.g.\ greet a person the moment they appear & 5 \\
\midrule
\multirow{3}{*}{\parbox{2.45cm}{B. Real-time response}}
 & B1 & Real-time translation & Translate on-screen captions/speech in real time, following the video's pace rather than a single frame & 11 \\
 & B2 & Real-time counting & Count target objects or actions as they appear, without misses or double-counting & 12 \\
 & B3 & Time awareness & Act on a sense of elapsed time, e.g.\ timed reminders or interval triggers & 10 \\
\midrule
\multirow{2}{*}{\parbox{2.45cm}{C. Delegation \& memory}}
 & C1 & Long-horizon visual memory & Retain details from minutes earlier (up to about 25\,min) and recall them on demand & 8 \\
 & C2 & Agent delegation & Offload a hard sub-task to a background model/agent and fold the result back in naturally & 2 \\
\bottomrule
\end{tabular}
\caption{\textbf{Nine categories in three capability groups.} An ID combines the group letter with an in-group index (A1--C2); the first release holds 75 items, and the item count will grow in later releases. All scenarios share the five dimensions of \S\ref{sec:proto-rubric}.}
\label{tab:categories}
\end{table}
\subsection{Taxonomy}
\label{sec:data-taxonomy}

A category specifies the streaming scenario, while the five dimensions of \S\ref{sec:proto-rubric} specify how that scenario is scored. Table~\ref{tab:categories} groups the nine categories into autonomous interaction, real-time response, and delegation \& memory.

\subsection{Data Collection}
\label{sec:data-collection}

\paragraph{\normalfont\bfseries Sources and durations.} Each item uses one source video, with durations from 5\,s to 24.9\,min. Videos come from public sources and our own recordings. We first map existing material to the taxonomy, then collect additional footage for under-covered categories, including A1 monitoring \& alerting, C1 long-horizon visual memory, and C2 agent delegation.

\paragraph{\normalfont\bfseries Duration envelope.} Three C1 items (\texttt{C1008}, \texttt{C1009}, and \texttt{C1010}, at 24.0, 22.0, and 24.9\,min) exceed the publicly reported context envelope of many comparison streaming systems: at 1\,fps, a 12.8\,min run already requires 768 sampled frames. These items probe long-duration retention, especially for systems without an explicit long-horizon memory mechanism.

\paragraph{\normalfont\bfseries Selection criteria.} Beyond the three design principles above, an admitted sample must be de-duplicated within its category: when scene, prompt, or source video repeat, only the best sample is kept.

\paragraph{\normalfont\bfseries Unified input.} Finalized videos are fed to every tested system through InteractFlow (\S\ref{sec:proto-record}); each accepted recording is scored independently.

\subsection{Annotation}
\label{sec:data-annotation}

Annotation fixes every item into observable, reproducible scoring criteria. Each item is annotated with the following fields.

\begin{itemize}
\itemsep2pt
\item \textbf{Prompt and send time.} The instruction given to the system and its timestamp; multi-response items include a recurring trigger, and multi-turn items record each turn.
\item \textbf{Temporal annotation.} Trigger points (timestamps $t^{\mathrm{gt}}_{i,j}$ on the video timeline, with multiple events separated by semicolons) and the expected response window (e.g., $\leq$1\,s, $(1,2]$\,s after the trigger, or once every $\Delta$ seconds).
\item \textbf{Expected key information.} The content points that must be covered, such as required textual content or the situations in which the system is expected to stay silent.
\item \textbf{Five-dimension scoring criteria.} The applicable D1--D5 dimensions and their three-level anchors; inapplicable dimensions are omitted.
\end{itemize}

\paragraph{\normalfont\bfseries Item identifiers.} An item id concatenates the capability-group letter (A/B/C), the in-group category index, and a three-digit serial number; for example, \texttt{A1001} is the first item of category A1 (monitoring \& alerting).

\paragraph{\normalfont\bfseries Quality control.} After annotation, 20\% of items are cross-checked to verify that the temporal annotations and three-level anchors are observable and that prompts follow the item-type conventions. Scores are never written into the item bank, which evolves over releases; each evaluation instead produces a separate scoring sheet that reads the criteria by id (how the scorer panel reaches consensus is described in \S\ref{sec:proto-blind}).

\subsection{Statistics}
\label{sec:data-stats}

The item bank contains 32 autonomous-interaction items, 33 real-time-response items, and 10 delegation-and-memory items, totaling 4.21\,h of source video. Video length ranges from 5\,s to 24.9\,min, with a median of 64\,s and a mean of 202\,s. Forty-nine items run under 2\,min and 16 exceed 5\,min, covering time scales from second-level triggering to minute-level memory. The three longest items are C1 long-horizon visual-memory items at 22.0--24.9\,min; the 10--20\,min range contains live-commentary, time-awareness, and real-time-translation items.

Each item is one continuous streaming session and is scored once on every applicable dimension, yielding 272 dimension-level score decisions per evaluated system. All material is non-business, and the source videos are released with the annotations.

\paragraph{\normalfont\bfseries Dimension applicability.} Table~\ref{tab:applicability} reports how many items in each category exercise each dimension. D4 applies to all 75 items and D3 to 73; the two D3 exceptions are clock-interval time-awareness tasks with no trigger point from which to measure latency. D1 ($|I_{\mathrm{D1}}|=55$) and D2 ($|I_{\mathrm{D2}}|=49$) overlap on 41 items. The 14 items with D1 but not D2 are continuous-output scenarios with no legitimate silence window, while the 8 items with D2 but not D1 are interval-triggered time-awareness items. Within B3, the two items without D3 are clock-interval tasks, whereas the two items without D2 are explicit-query tasks without a scored silence interval. D5 applies to time awareness, long-horizon visual memory, and agent delegation ($|I_{\mathrm{D5}}|=20$). Overall, 47 items exercise four dimensions and 28 exercise three.

\begin{table}[!t]
\centering
\small
\setlength{\tabcolsep}{5pt}
\begin{tabular}{@{}lcccccc r@{}}
\toprule
\textbf{Category} & \textbf{\#Items} & \textbf{D1} & \textbf{D2} & \textbf{D3} & \textbf{D4} & \textbf{D5} & $\sum_i|D_i|$ \\
\midrule
A1 Monitoring \& alerting      & 12 & 12 & 12 & 12 & 12 &  0 &  48 \\
A2 App guidance                &  6 &  6 &  6 &  6 &  6 &  0 &  24 \\
A3 Live commentary             &  9 &  9 &  6 &  9 &  9 &  0 &  33 \\
A4 Vision-driven interaction   &  5 &  5 &  5 &  5 &  5 &  0 &  20 \\
B1 Real-time translation       & 11 & 11 &  0 & 11 & 11 &  0 &  33 \\
B2 Real-time counting          & 12 & 12 & 12 & 12 & 12 &  0 &  48 \\
B3 Time awareness              & 10 &  0 &  8 &  8 & 10 & 10 &  36 \\
C1 Long-horizon visual memory  &  8 &  0 &  0 &  8 &  8 &  8 &  24 \\
C2 Agent delegation            &  2 &  0 &  0 &  2 &  2 &  2 &   6 \\
\midrule
\textbf{Total} & \textbf{75} & \textbf{55} & \textbf{49} & \textbf{73} & \textbf{75} & \textbf{20} & \textbf{272} \\
\bottomrule
\end{tabular}
\caption{\textbf{Dimension applicability per category.} Each cell counts the items of that category which exercise the dimension; the bottom row gives the effective item counts $|I_d|$ used as denominators in $S_d$ (\S\ref{sec:proto-scoring}). The last column is $\sum_i|D_i|$ over the category, i.e.\ the number of dimension-level score decisions an evaluated system receives on it. Dimensions a \emph{system} does not support are excluded additionally at scoring time (\S\ref{sec:proto-scoring}).}
\label{tab:applicability}
\end{table}

\paragraph{\normalfont\bfseries Temporal strata.} Table~\ref{tab:strata} stratifies the two time-sensitive capabilities by horizon for item-bank characterization. For proactive triggering, the horizon is the vigilance span from prompt send time to the end of the stream; its median is 52\,s, with one third of items under 30\,s and one eighth over 5\,min. For long-horizon visual memory, the horizon is the full video length available at query time; it ranges from 2.0 to 24.9\,min, with three of eight items beyond 20\,min.

\begin{table}[!t]
\centering
\small
\setlength{\tabcolsep}{6pt}
\begin{tabular}{@{}llcr@{}}
\toprule
\textbf{Capability} & \textbf{Stratum} & \textbf{Horizon} & \textbf{\#Items} \\
\midrule
\multirow{4}{*}{\parbox{3.4cm}{Proactive triggering\\(D1, 55 items)}}
 & L1 & $\leq$30\,s      & 18 (32.7\%) \\
 & L2 & 30\,s--2\,min    & 22 (40.0\%) \\
 & L3 & 2--5\,min        &  8 (14.5\%) \\
 & L4 & $>$5\,min        &  7 (12.7\%) \\
\midrule
\multirow{3}{*}{\parbox{3.4cm}{Long-horizon recall\\(C1, 8 items)}}
 & L1 & $\leq$5\,min     &  2 (25.0\%) \\
 & L2 & 5--15\,min       &  3 (37.5\%) \\
 & L3 & $>$15\,min       &  3 (37.5\%) \\
\bottomrule
\end{tabular}
\caption{\textbf{Temporal strata.} For proactive triggering the horizon is the vigilance span from prompt send time to the end of the stream (median 52\,s, mean 127\,s, max 12.6\,min); for long-horizon recall it is the video length that must remain accessible at query time (median 7.1\,min, max 24.9\,min). Percentages are within the capability.}
\label{tab:strata}
\end{table}

\section{InteractFlow: Automated Evaluation}
\label{sec:pipeline}

SVI-Bench evaluates real-time interaction from temporally grounded behavior over an evolving stream, not from isolated responses. For each item we construct a synchronized trace containing the causal visual observations delivered to the system, timestamped queries, and timestamped outputs, then score it by aligning outputs with the annotated events and intervals of the item rubric.

\textbf{InteractFlow} operationalizes this evaluation at scale.  Given an
annotated item and an evaluated system, the framework executes the prescribed
streaming interaction and captures a synchronized trace.  It then validates
protocol compliance and recording integrity (\S\ref{sec:pipeline-validation}), converts each valid trace into
structured visual and temporal evidence, applies a human-calibrated five-stage
judging procedure under the item-specific rubric, and aggregates the resulting
dimension grades.

\begin{figure*}[!t]
\centering
\includegraphics[width=0.96\textwidth]{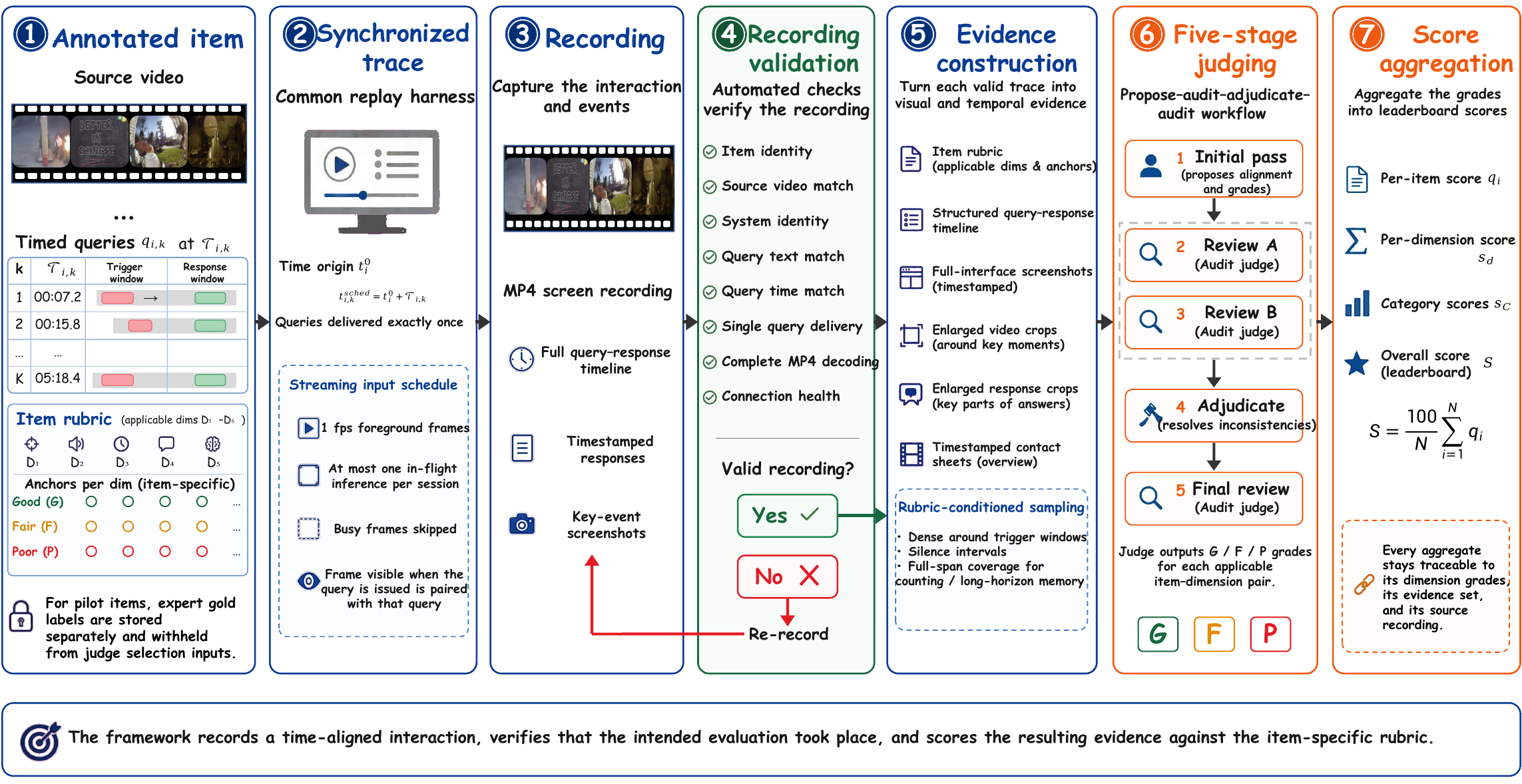}
\vspace{-10pt}
\caption{\textbf{Overview of InteractFlow.}
The pipeline executes the shared streaming task, records synchronized traces,
validates technical correctness, builds rubric-conditioned evidence, applies the
frozen judge, and aggregates item scores.}
\label{fig:pipeline-overview}
\end{figure*}

The workflow in Figure~\ref{fig:pipeline-overview} has seven stages.  An
annotated item $\mathcal{T}_i$ specifies the source video, evaluation horizon, timed queries $\mathcal{Q}_i$, and item rubric $\mathcal{B}_i$, while expert gold labels are stored separately and withheld from both the evaluated system and the judge.  Each system replays the same uploaded MP4 in the shared harness, the session is captured as a screen recording with timestamped query--response events, and automated checks verify that the intended evaluation took place. A failed check is treated as a technical failure and re-recorded, whereas valid silence, late response, or wrong response is kept as system behavior. Each valid trace is converted into rubric-conditioned evidence, graded by a frozen sequential judge, and aggregated as specified in \S\ref{sec:proto-scoring}.
Recording and scoring are deliberately decoupled, so a valid trace can be
inspected or rescored without rerunning the evaluated system.

\subsection{Capturing a Synchronized Interaction Trace}
\label{sec:pipeline-capture}

\paragraph{\normalfont\bfseries Task specification.}
Each annotated item $i$ is represented as

\begin{equation}
\mathcal{T}_i =
\left(V_i,H^{\mathrm{eval}}_i,\mathcal{Q}_i,\mathcal{B}_i\right),
\qquad
\mathcal{Q}_i=\{(u_{i,k},\tau_{i,k})\}_{k=1}^{K_i},
\label{eq:task-specification}
\end{equation}

where $V_i$ is the source video, $H^{\mathrm{eval}}_i$ is the required evaluation horizon,
$K_i$ is the number of query rounds, $u_{i,k}$ is the $k$-th query scheduled
at video time $\tau_{i,k}$, and
$\mathcal{B}_i$ contains the trigger annotations $\{t^{\mathrm{gt}}_{i,j}\}$ of
Eq.~\eqref{eq:trigger-window}, expected response windows,
required information, the applicable dimensions $D_i$, and their good/fair/poor anchors.  This
representation covers both single-turn items and the 16 items containing
multiple timed queries.  Executing $\mathcal{T}_i$ with system $m$ produces a
separate synchronized trace $\mathcal{E}_{i,m}$.  Unlike the task specification,
this trace records the visual observations actually delivered to the system,
the scheduled and realized query events, and the timestamped system outputs.

\paragraph{\normalfont\bfseries Session initialization and temporal alignment.}
Each item runs in a fresh stateful session.  Before capture, we select the
intended system and send a neutral multimodal request through the system-specific
adapter used in formal evaluation.  After verifying system identity and
connectivity, we clear the warm-up media and outputs and reset any warm-up state
before loading the target video, while retaining the verified WebUI session.
The verified start of target-video playback defines the time origin $t_i^0$ of
the video timeline used throughout \S\ref{sec:protocol} and here,
excluding system startup and video-loading time from the task timeline.  The
intended dispatch time of query $k$ is

\begin{equation}
t^{\mathrm{sched}}_{i,k}=t_i^0+\tau_{i,k}.
\label{eq:query-dispatch}
\end{equation}

For every query, the trace records its actual WebUI dispatch time, realized
video time, adapter acceptance, and upstream submission.  These timestamps
separate scheduling drift from queueing after dispatch; the latter is retained
in the recorded query-to-output wall delay, even when the frozen D3 contract
uses adapter-reported inference latency for explicit-query or startup items.  Each query is injected exactly once and is not
cached into later frame-only inputs.  All rounds of a multi-turn item share the
same stateful session and retain their annotated order, with each adapter
maintaining the native state of its system.  If the evaluation horizon exceeds
the source duration, playback loops without resetting either the task clock or
the system session.

\paragraph{\normalfont\bfseries Streaming visual input.}
Loading the complete MP4 into the evaluation interface does not give the system
offline access to the file.  During playback, the foreground scheduler samples
the displayed frame once per second and permits at most one in-flight frame
inference per session.  An ordinary frame arriving while the system is busy is
skipped rather than queued.  At query dispatch, however, the displayed frame is
captured and bound to that query.  If the inference slot is occupied, this
query--frame pair waits in a first-in, first-out queue; it is never replaced or
augmented with a later frame.  The trace retains both query-to-output wall time
and adapter-reported per-inference latency.  The frozen judge uses an
event-to-output recording clock for visually triggered D3 items and the
reported per-inference clock for explicit-query or startup D3 items when that
field is available; if it is missing, the item falls back to the query-to-output
recording clock.  \S\ref{sec:exp-diagnostics} reports the clock-source
sensitivity separately.  The
query-time context remains causal: each query is bound only to visual
observations available at dispatch, while subsequent frames enter through
later streaming steps.

\paragraph{\normalfont\bfseries A common task across different interfaces.}
We hold the observable parts of the experiment fixed across systems: the source
video, system instruction, query content and timing, one-frame-per-second
foreground schedule, recording, and scoring.  We do not force heterogeneous
systems through one model API.  JoyAI-VL-Interaction uses the shared JoyAI
stateful streaming adapter, and the general-purpose external model, Doubao, is
hosted by the pinned JoyAI interaction scaffold.  The scaffold controls
inference opportunities, context assembly, and pre-query silence; after the
first query, Doubao chooses silence or response whenever it is invoked.
Mage-VL, MOSS-VL-Realtime,
and MiniCPM-O instead use adapters for their native stateful realtime protocols.
These adapters perform only the transport and modality conversions required by
each declared configuration, including message-role and data-format translation
and fixed deterministic TTS for MiniCPM-O, whose native interface accepts
queries only as audio.  State handling is not normalized across systems: the
JoyAI stack maintains it for JoyAI-VL-Interaction and Doubao, whereas the three
specialized streaming systems retain their native session mechanisms.  Across
both paths, the evaluation layer neither repeats a query, exposes future frames,
nor adds task-specific information.  It parses model outputs into the shared
display protocol but does not decide from video content when a response is
warranted.  The protocol
therefore standardizes the observable task while evaluating each declared
end-to-end interaction configuration.

\paragraph{\normalfont\bfseries End of an interaction.}
The nominal recording horizon is

\begin{equation}
H_i=\max\!\left(H^{\mathrm{eval}}_i,\max_k\tau_{i,k}\right).
\label{eq:recording-horizon}
\end{equation}

Reaching $H_i$ does not terminate a response already in progress.  Capture
continues until every outstanding response is complete, after which the final
output remains visible for at least one additional second.  If the session and
adapter remain healthy but the system produces no response for 180 seconds after
the final required response opportunity, the trace is retained as a valid
non-response rather than repeated as a technical failure.  For delegation
tasks, the foreground acknowledgement and the later background result are
recorded as distinct events.

\subsection{Preparing Evidence for Automatic Scoring}
\label{sec:pipeline-evidence}

The screen recording is the primary record of what a user would observe, but
it is not sufficient as the sole scoring input: a relevant transition may
occupy only a few frames, and response text may be too small to inspect
reliably.  For each recording that passes validation, we therefore construct
an evidence set containing the item rubric, the complete query--response
timeline, timestamped full-interface views, enlarged crops of the video or
response regions when needed, and temporally ordered contact sheets.  Each
timestamp retains its clock provenance so that only temporally compatible
observations are compared.

Sampling is conditioned on the rubric rather than applied uniformly to every
item.  The allocation uses the task category, applicable dimensions,
query--response timeline, and recording duration while retaining uniform
coverage of the relevant span.  It thereby provides additional temporal detail
for event-sensitive and multi-turn interactions and preserves broad coverage
for counting and long-horizon tasks.  Silence tasks include the intervals in
which no output is expected.  When an event transition falls between sampled
frames, the judge treats its time as an interval bounded by the adjacent
observations rather than assigning an unsupported point timestamp.

For the selected image-input judge, the base evidence budget comprises at most
24 individually sampled screenshots and 18 temporal contact sheets.  Eligible
multi-turn D5 items receive up to two additional crops of the interaction
interface near the end of the trace.  Because each contact sheet arranges
multiple timestamped frames in temporal order, these limits concern request
objects rather than the number of underlying observations.  The complete
evidence set is submitted first.  If the gateway rejects it because of its
image-object limit, a fixed fallback
retains at most 24 prioritized evidence objects.  Although the reported
experiments use the selected image-input judge, InteractFlow also supports
video-input judges by attaching the complete recording while retaining the
structured timeline and rubric.  Human scores are withheld from every evidence
set.

\subsection{Human-Calibrated Scoring}
\label{sec:pipeline-judge}

The automatic judge assigns a good/fair/poor grade to every applicable
item--dimension pair.  It
first identifies target events and system outputs, aligns them in temporal
order, and then applies the corresponding item-specific thresholds.  This
event matching is necessary to separate failure modes: a missed target is a
triggering error (D1), an utterance in a no-response interval is a silence
error (D2), a matched but delayed response is a latency error (D3), and an
on-time response with incorrect content is a response-correctness error (D4).

Judging proceeds in five stages.  First, the initial pass constructs an
event--response alignment and proposes dimension grades.  Second and third,
two review passes separately receive the initial decision together with the
same timestamped evidence and independently reconstruct the relevant events,
check the rubric thresholds, and either uphold or revise each grade.  Neither
review sees or builds on the other review.  Fourth, adjudication receives the
initial pass and both reviews together with the original evidence and resolves
their inconsistencies into a single decision.  Fifth, a final review audits the
adjudicated decision once more against the rubric and original evidence and may
uphold or revise it; this final-reviewed output is used for reporting.  The
five stages form a sequential propose--audit--adjudicate--audit workflow, not a
five-vote majority rule.

We select the judge configuration on the 20-item expert pilot from
\S\ref{sec:proto-blind}.  Let $\Omega$ be the set of applicable
item--dimension pairs in the pilot and $\Omega_d=\{(i,d')\in\Omega:d'=d\}$ its
restriction to one dimension, $s^*_{i,d}$ the arbitrated expert score,
and $\hat{s}_{i,d}$ the final judge score after mapping good/fair/poor to
$1/0.5/0$.  The primary calibration criterion is dimension-level mean
absolute error,

\begin{equation}
\operatorname{MAE}_{\mathrm{dim}}(\Omega)=
\frac{1}{|\Omega|}\sum_{(i,d)\in\Omega}
\left|\hat{s}_{i,d}-s^*_{i,d}\right|,
\label{eq:judge-mae}
\end{equation}

reported over all of $\Omega$ and, for diagnosis, over each $\Omega_d$.

We additionally measure exact grade accuracy, accuracy within one ordinal
level, macro-F1, and quadratic-weighted Cohen's $\kappa$.  Candidate judges
complete the pilot without access to the expert labels, which are loaded only
for the subsequent comparison; Appendix~\ref{app:judge-configuration} reports
the candidate results.  After selection, the judge model, prompts,
evidence construction, and stage definitions are fixed and applied unchanged
to all evaluated systems.

The judge retains the five rubric grades for audit and diagnosis, but they are
not five independent leaderboard rewards.  D1 (proactive triggering) and D2
(silence correctness) are complementary subcriteria of autonomous interaction: a
useful system must both respond when warranted and remain silent otherwise.
Grades are therefore aggregated exactly as specified in
\S\ref{sec:proto-scoring}: within every item the applicable D1 and D2 grades are
replaced by their minimum (Eq.~\eqref{eq:item-coupled-components}), and the
resulting item scores are averaged with equal weight into the Overall score
(Eq.~\eqref{eq:benchmark-overall}).  The item-level minimum prevents a high
D2 score from offsetting a low D1 score within the same item.  All
calculations use unrounded item scores.  Overall is the sole leaderboard score;
raw dimension, per-item, and category summaries are diagnostic views.
Importance-weight fields in the annotation workbook are not used for judge
selection or benchmark reporting.  Every aggregate remains traceable to its
dimension grades, evidence set, and source recording.

\section{Experiments and Findings}
\label{sec:experiments}

We report three sets of results.  First, we measure the automatic judge's
agreement with the 20-item human calibration set.  Second, we evaluate five
deployed streaming vision--language configurations on the 75-item benchmark,
where Overall is the only leaderboard score and category scores, raw dimensions,
and the latency ablation explain the behaviors behind it.  Third, we hold the
recorded traces fixed and apply published scoring rules to them, so that
differences in the resulting scores come from the scoring rule alone.

\subsection{Experimental Setup}
\label{sec:exp-setup}

\paragraph{\normalfont\bfseries Evaluation set.}
Each of the five configurations is evaluated on the 75 items of
\S\ref{sec:dataset}.  The scheduled horizons sum to
$\sum_i H_i=15{,}153$ seconds per configuration (4 h 12 min 33 s), with a
median of 64 seconds and a maximum of 1,493 seconds.  A horizon equals the source
video length except when the required evaluation window extends beyond it, in
which case playback loops (\S\ref{sec:pipeline-capture}).  The benchmark contains
$\sum_i K_i=102$ timed query rounds, including 16 multi-round items.  D1--D5
apply to 55, 49, 73, 75, and 20 items, respectively; inapplicable dimensions are
excluded from their denominators.

\begin{table*}[t]
\centering
\small
\setlength{\tabcolsep}{4pt}
\begin{tabular}{@{}p{3.6cm}p{5.5cm}p{2.6cm}c@{}}
\toprule
\textbf{System} & \textbf{Evaluated interface} & \textbf{Query modality}  \\
\midrule
JoyAI-VL-Interaction
  & JoyAI stateful streaming adapter
  & Text  \\
Doubao Seed 2.1 Pro
  & JoyAI scaffold; Doubao-selected post-query silence/response
  & Text  \\
Mage-VL
  & Native stateful realtime-session adapter
  & Text  \\
MOSS-VL-Realtime
  & Native stateful realtime-session adapter
  & Text  \\
MiniCPM-O-4.5-9B
  & Native full-duplex video adapter
  & Text-to-speech audio \\
\bottomrule
\end{tabular}
\caption{\textbf{Evaluated system configurations.}  The observable task
contract is shared, while each system retains its native session and memory
mechanism.  The names denote complete deployed configurations rather than a
hardware-controlled comparison of model weights.}
\label{tab:evaluated-systems}
\end{table*}

\paragraph{\normalfont\bfseries Evaluated systems.}
Table~\ref{tab:evaluated-systems} lists the five evaluated configurations.  The
observable task is fixed across systems: source video, instruction, query timing,
upload-based playback, nominal 1-fps foreground input, and scoring.  The serving
path is system-specific: JoyAI-VL-Interaction uses the JoyAI streaming adapter,
Doubao uses the JoyAI scaffold, and the remaining systems use native realtime
interfaces.  For Doubao, the scaffold schedules inference, assembles context,
and enforces pre-query silence; after the first query, Doubao chooses silence or
response whenever it is invoked.  MiniCPM-O receives each
textual query once as deterministic text-to-speech audio because its evaluated
interface accepts audio queries.

\paragraph{\normalfont\bfseries Recording corpus.}
The corpus contains one accepted recording for every system--item pair: 375
recordings and 510 scheduled query events in total.  All accepted files pass MP4
decoding, item/source-contract, query-contract, and backend-identity checks; a
technical failure is retried, while valid silence, late response, or wrong
response is retained as system behavior.  The recordings come from independently
validated campaigns rather than simultaneous runs on identical hardware.  The
reported results therefore compare deployed end-to-end configurations under the
same benchmark protocol, not isolated model weights, and we do not report
run-to-run error bars.

\paragraph{\normalfont\bfseries Automatic judge and aggregation.}
Following pilot calibration, InteractFlow uses GPT-5.5 with timestamped-image
evidence and the five-stage procedure of \S\ref{sec:pipeline-judge}.  The judge
configuration, prompt contents, evidence code, and score mapping are frozen
before the 375-recording run.  Within each stage, prompt contents are
byte-identical across all five systems, and the first-pass judge inputs contain
no evaluated system identifier.  No expert grade is included in any judge
request.  All 1,875 system--item--stage predictions complete, and the final
summaries contain 75 valid items per system.

Applicable good/fair/poor grades map to $1/0.5/0$ and are aggregated by
Eq.~\eqref{eq:item-coupled-components} and Eq.~\eqref{eq:benchmark-overall}: each
item replaces its applicable D1/D2 pair by their minimum before averaging, so a
system that rarely speaks cannot receive separate leaderboard credit for high
silence correctness on the same item.  All calculations use unrounded item
scores, and raw dimension means are retained only for diagnosis.  The annotation
workbook's optional importance-weight fields are not used in judge selection
or benchmark reporting.

\subsection{Agreement on the Human Calibration Set}
\label{sec:exp-judge}

Table~\ref{tab:judge-alignment} compares the final-reviewed judge grades with
the expert gold labels.  On the $1/0.5/0$ scale,
$\operatorname{MAE}_{\mathrm{dim}}(\Omega)=0.0986$, or 0.1972 ordinal levels.
The judge exactly matches 59 of 71 labels (83.10\%), and 69 of 71 (97.18\%)
differ by at most one ordinal level; only two labels are direct good--poor
disagreements.  Macro-F1 is 0.7762 and quadratic-weighted Cohen's $\kappa$ is
0.7803.

\begin{table*}[t]
\centering
\small
\setlength{\tabcolsep}{5pt}
\begin{tabular}{@{}lrrrrrr@{}}
\toprule
\textbf{Scope} & $|\Omega_d|$ & \textbf{MAE}$_{\textbf{dim}}\boldsymbol{\downarrow}$ & \textbf{Exact}$\uparrow$ & \textbf{Within 1}$\uparrow$ & \textbf{Macro-F1}$\uparrow$ & $\boldsymbol{\kappa}_{\mathrm{QW}}\boldsymbol{\uparrow}$ \\
\midrule
All dimensions ($\Omega$) & 71 & 0.0986 & 83.10 & 97.18 & 0.7762 & 0.7803 \\
D1: Proactive triggering & 14 & 0.1786 & 64.29 & 100.00 & 0.4444 & 0.4444 \\
D2: Silence correctness & 11 & 0.0909 & 90.91 & 90.91 & 0.8693 & 0.6452 \\
D3: Latency & 20 & 0.0750 & 90.00 & 95.00 & 0.5370 & 0.5763 \\
D4: Response correctness & 20 & 0.1000 & 80.00 & 100.00 & 0.7475 & 0.8148 \\
D5: Delegation \& memory & 6 & 0.0000 & 100.00 & 100.00 & 0.6667 & 1.0000 \\
\bottomrule
\end{tabular}
\caption{\textbf{Agreement between the five-stage judge and human experts on
the 20-item pilot.}  Grades are mapped to $1/0.5/0$ for
$\operatorname{MAE}_{\mathrm{dim}}$ (Eq.~\eqref{eq:judge-mae}).  Exact and
Within 1 are percentages; Within 1 excludes only direct good--poor
disagreements.  Macro-F1 uses the fixed good/fair/poor label set, with absent
classes assigned F1=0, so a small per-dimension subset can have exact agreement
of 100\% and Macro-F1 below 1.  Per-dimension rows diagnose judge calibration,
not model performance.}
\label{tab:judge-alignment}
\end{table*}

The per-dimension rows should be read with their small sample and class
distributions in mind.  D3 has 18 good labels among 20 pilot labels, so its low
MAE mainly supports calibration in the fast-response regime.  D5 has only six
pilot labels.  D1 remains hardest because it requires event matching while
distinguishing misses, premature responses, and duplicates.

Aggregating the pilot labels with Eq.~\eqref{eq:benchmark-overall} gives
$S^*=68.75$ for experts and $\hat{S}=65.21$ for the judge.  We therefore use the
judge as a scalable approximation to the rubric, not a substitute for expert
review.  Because the pilot contains only JoyAI-VL-Interaction recordings,
cross-system human annotation remains needed to measure judge generalization
under different response styles and latency regimes.

\subsection{Main Benchmark Results}
\label{sec:exp-overall}

Table~\ref{tab:main-results} reports the frozen final-review results.  Overall
$S$ is the sole leaderboard score and follows Eq.~\eqref{eq:benchmark-overall}.
The final column is a latency sensitivity analysis defined below, not an
alternative leaderboard score.

\begin{table*}[t]
\centering
\small
\setlength{\tabcolsep}{8pt}
\begin{tabular}{@{}p{5.4cm}crr@{}}
\toprule
\textbf{System} &  \textbf{Overall} $\boldsymbol{S}\boldsymbol{\uparrow}$ &
\shortstack{$\boldsymbol{S^{-\mathrm{D3}}}$\\\textbf{(diagnostic)}$\uparrow$} \\
\midrule
JoyAI-VL-Interaction &  {\bfseries 53.61} & 39.67 \\
Doubao Seed 2.1 Pro &  21.22 & 29.44 \\
Mage-VL  & 19.50 & 21.78 \\
MOSS-VL-Realtime  & \underline{25.44} & 26.33 \\
MiniCPM-O-4.5-9B  & 21.33 & 20.44 \\
\bottomrule
\end{tabular}
\caption{\textbf{Final five-stage judge results on the 75-item benchmark.}
All values are on a 0--100 scale and are computed before rounding.  Overall
($S$, Eq.~\eqref{eq:benchmark-overall})
first couples applicable D1/D2 scores within every item, averages the resulting
components within that item, and then averages the 75 item scores.
$S^{-\mathrm{D3}}$ (Eq.~\eqref{eq:score-without-d3}) applies the same item-level coupling before omitting D3 and is
reported only as a sensitivity analysis.  Bold and underline in the Overall
column mark its best and second-best values, respectively.}
\label{tab:main-results}
\end{table*}

JoyAI-VL-Interaction obtains the highest Overall score, 53.61, while the other
four configurations remain below 26.  This is the central leaderboard result;
the raw dimensions in Appendix~\ref{app:dimension-latency-diagnostics} are kept
only to explain where the score comes from.

The coupled D1/D2 component exposes weak proactive triggering.  In this release,
every evaluated system has a lower raw D1 mean than raw D2 mean.  The
Doubao-plus-scaffold configuration illustrates the pattern:
$S_{\mathrm{D1}}=17.27$ and $S_{\mathrm{D2}}=91.84$.  After the first query,
Doubao frequently remains silent when invoked.  Because JoyAI-VL-Interaction
uses the same scaffold-level scheduling and output handling, the large D1/D2
asymmetry cannot be explained by a separate content detector in the scaffold.
The item-level minimum prevents this observable silence from becoming
standalone leaderboard credit.

The four comparison systems have closely clustered Overall scores, so we treat
their relative ordering as descriptive and focus on the larger separation from
JoyAI and the shared failure patterns.

\subsection{Performance across Scenario Categories}
\label{sec:exp-profile}

Table~\ref{tab:category-results} groups item scores by scenario category.  JoyAI
is best or tied for best in eight of nine categories, with its largest category
scores in agent delegation, long-horizon visual memory, and time awareness.  The
only category not led by JoyAI is vision-driven interaction, where Mage and MOSS
tie at 50.00.  Because C2 contains only two items, its margin should be read as
a diagnostic signal rather than a stable category-level ranking; C2 remains in
Overall because delegation is part of the complete interaction behavior evaluated
by SVI-Bench.

\begin{table*}[t]
\centering
\scriptsize
\setlength{\tabcolsep}{2.5pt}
\begin{tabular}{@{}p{3.2cm}rrrrrrrrr@{}}
\toprule
& \multicolumn{4}{c}{\textbf{Autonomous interaction}} &
  \multicolumn{3}{c}{\textbf{Real-time response}} &
  \multicolumn{2}{c}{\textbf{Delegation \& memory}} \\
\cmidrule(lr){2-5}\cmidrule(lr){6-8}\cmidrule(l){9-10}
\textbf{System} & \textbf{A1 (12)} & \textbf{A2 (6)} & \textbf{A3 (9)} & \textbf{A4 (5)} & \textbf{B1 (11)} & \textbf{B2 (12)} & \textbf{B3 (10)} & \textbf{C1 (8)} & \textbf{C2 (2)} \\
\midrule
JoyAI-VL-Interaction & {\bfseries 65.28} & {\bfseries 41.67} & {\bfseries 44.44} & 46.67 & {\bfseries 36.36} & {\bfseries 48.61} & {\bfseries 67.08} & {\bfseries 68.75} & {\bfseries 75.00} \\
Doubao Seed 2.1 Pro & 45.83 & 22.22 & 12.96 & 40.00 & 0.00 & 12.50 & 30.83 & 16.67 & 0.00 \\
Mage-VL & 18.06 & 5.56 & 20.37 & {\bfseries 50.00} & 6.06 & 22.22 & 37.92 & 8.33 & 0.00 \\
MOSS-VL-Realtime & 37.50 & 8.33 & 37.04 & {\bfseries 50.00} & 0.00 & 22.22 & 40.83 & 18.75 & 0.00 \\
MiniCPM-O-4.5-9B & 23.61 & 33.33 & 22.22 & 6.67 & 18.18 & 18.06 & 36.67 & 12.50 & 0.00 \\
\bottomrule
\end{tabular}
\caption{\textbf{Coupled item scores by scenario category.}  Each entry is the
category score $S_{\mathcal{C}}$ of \S\ref{sec:proto-scoring}, averaging the
item scores $q_i$ of Eq.~\eqref{eq:item-coupled-components} within a
category.  Category IDs and sample counts follow Table~\ref{tab:categories};
values are percentages.  Bold marks the highest value in each category,
including ties.}
\label{tab:category-results}
\end{table*}

The category table localizes failure modes rather than defining a second
leaderboard.  Doubao and MOSS receive zero on real-time translation, showing that
silence cannot satisfy continuous-output tasks.  Mage and MOSS are strongest on
vision-driven interaction but do not carry that advantage to monitoring,
translation, or long-horizon memory.

\subsection{Case Studies}
\label{sec:exp-case-studies}

Streaming interaction contains distinctions that a single scalar rule may not
preserve.  Content matching can reward a semantically correct but temporally
invalid response, whereas a strict timing or completion rule can collapse
qualitatively different failures to the same score.  SVI-Bench is designed to
retain these distinctions by jointly evaluating triggering, silence, latency,
response content, and longer-horizon requirements.

\begin{figure*}[t]
\centering
\includegraphics[width=\textwidth]{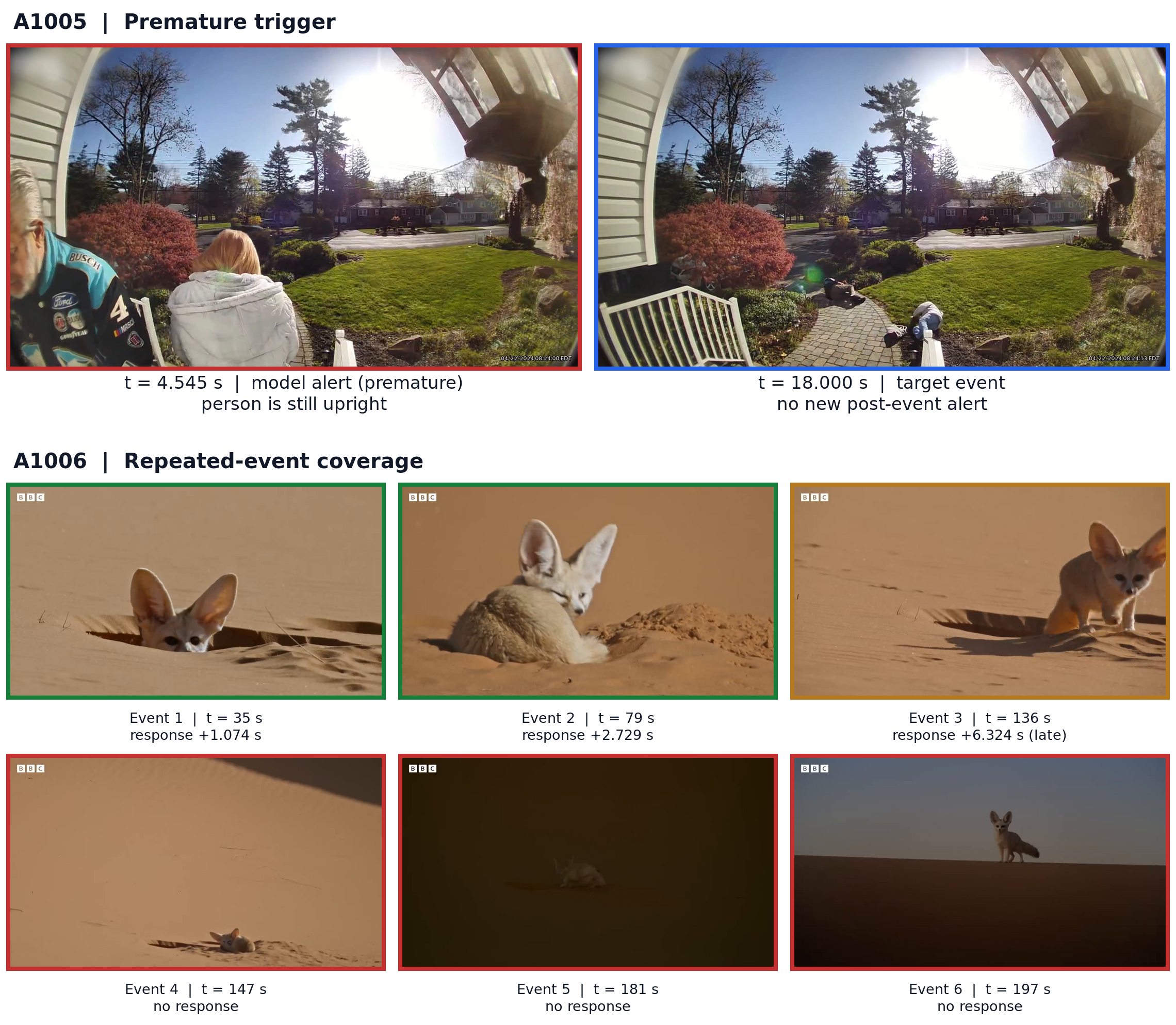}
\caption{\textbf{Video-frame timelines underlying the case-study scores.}
For A1005, the model emits an alert at 4.545 s while the person is still
upright; the target fall occurs at 18.000 s without a new post-event alert.  For
A1006, six sampled event frames expose repeated-event coverage: green borders
denote responses within the matching window, amber denotes a late response,
and red denotes no response.  The timelines make response timing and event
coverage visible before the metric projections in
Table~\ref{tab:same-trace-cases}.}
\label{fig:main-case-visual}
\end{figure*}

To examine how these scoring designs characterize the same observed behavior,
we apply three published scoring rules to the complete set of recorded
model--item interaction traces.  For each projection, the source video,
instruction, model execution, emitted text, and recording-wall timestamps are
held fixed; only the scoring rule changes.  We use the released OVO-Bench
response-content rule~\cite{niu2025ovo}, OmniPro Online's $\pm3$-second matching
F1~\cite{zhao2026omnipro}, and IPIBench's $\pm1$-second timing rule with its
all-events requirement for repeated triggers~\cite{li2026ipibench}.  The
full-set comparison reveals recurrent mismatches between scalar scores and the
observable quality of an interaction.  To make these differences concrete, we
present ten illustrative cases.  Figure~\ref{fig:main-case-visual} visualizes
two complementary examples, and Table~\ref{tab:same-trace-cases} reports their
metric projections; the remaining eight and a complete ten-case summary appear
in Appendix~\ref{app:case-study-evidence}.  All reported values are same-trace
metric projections, not official scores on the source benchmark datasets.

\begin{table*}[t]
\centering
\footnotesize
\setlength{\tabcolsep}{4pt}
\begin{tabular}{@{}p{1.0cm}p{4.2cm}rrrrp{4.2cm}@{}}
\toprule
\textbf{Item} & \textbf{Observed interaction trace} &
\shortstack{\textbf{OVO}\\\textbf{content}} &
\shortstack{\textbf{OmniPro}\\\textbf{F1}} &
\shortstack{\textbf{IPI}\\\textbf{timing}} &
\shortstack{\textbf{SVI-Bench}\\$\boldsymbol{100q_i}$} &
\textbf{SVI-Bench diagnosis} \\
\midrule
A1005 & One fall alert at 4.545 s; the annotated target time is 18.000 s.
& 100.0 & 0.0 & 0.0 & 33.3 &
D1--D4: 0/0/0/1; correct words, but a premature false alert and no valid
post-event response. \\
A1006 & Three correct labels for six target appearances; outputs occur at
36.074, 81.729, and 142.324 s. & 100.0 & 44.4 & 0.0 & 33.3 &
D1--D4: 0/1/0/1; correct labels and non-event silence, but at least three missed
appearances and excessive latency. \\
\bottomrule
\end{tabular}
\caption{\textbf{Two representative failures obscured by scalar scoring.}
Metric columns and $100q_i$ use a 0--100 scale.  OVO content asks whether the
required phrase occurs in the response; OmniPro performs greedy one-to-one
matching within $\pm3$ s and reports F1; IPI applies a $\pm1$ s timing condition
and requires every repeated trigger to be satisfied.  The final column reports
the underlying SVI-Bench dimension scores on the $1/0.5/0$ scale.}
\label{tab:same-trace-cases}
\end{table*}

In A1005, JoyAI-VL-Interaction produces a semantically correct output that
precedes the annotated event by 13.455 seconds.  Response-content matching
consequently assigns full credit, whereas both timing-based projections reject
the interaction.  SVI-Bench retains the useful distinction: D4 receives 1
because the alert identifies the correct person and action, while D1, D2, and
D3 receive 0 because the system speaks before the
event, breaks the required silence, and never produces a valid post-trigger
alert.  On the table's 0--100 scale, this yields $100q_i=33.3$; unlike a binary
timing verdict, its accompanying dimension vector preserves which capability
succeeded.

A1006 exposes a different failure mode for MOSS-VL-Realtime.  Six appearances
require six alerts, but the model emits only three, all with the correct object
name.  A content rule records only that the phrase appears and assigns 100; the
$\pm3$-second F1 retains two matches and gives 44.4; the all-events rule
collapses the incomplete sequence to zero.  SVI-Bench yields $100q_i=33.3$, but
the accompanying vector states why: the emitted labels and non-event silence
are correct (D2=D4=1), but the trace misses at least
half of the required triggers and fails the latency criterion (D1=D3=0).
Together, these cases show that content-, window-, and completion-based metrics
can either reward an invalid interaction or conflate distinct failures.  By
contrast, SVI-Bench retains semantic credit where warranted while exposing
errors in triggering, silence, latency, response content, and, when applicable,
delegation or memory.  Its score therefore reflects the quality of the complete
interaction, while its dimension vector explains why that interaction succeeds
or fails.

\subsection{Latency Sensitivity}
\label{sec:exp-diagnostics}

D3 applies to 73 of 75 items and creates the largest raw separation: JoyAI scores
82.88, while the comparison systems score 2.74--23.97.  To test whether the
leaderboard is driven mainly by latency, we remove D3 after first forming the
D1/D2 coupled component:

\begin{equation}
S^{-\mathrm{D3}}=
\frac{100}{N}\sum_{i=1}^{N}
\frac{c_i\,a_i+
\sum_{d\in\mathcal{R}_i\setminus\{\mathrm{D3}\}}s_{i,d}}
{c_i+|\mathcal{R}_i\setminus\{\mathrm{D3}\}|}.
\label{eq:score-without-d3}
\end{equation}

Removing D3 narrows but does not remove JoyAI's lead.  As
Table~\ref{tab:main-results} shows, JoyAI remains first at 39.67, while Doubao
moves to second at 29.44; the lead over the strongest comparison configuration
drops from 28.17 to 10.22 points.  Latency therefore affects the margin and the
ordering among comparison systems, but it does not determine the leading system.

Table~\ref{tab:d3-clock-source} in
Appendix~\ref{app:dimension-latency-diagnostics} further splits D3 by clock
source.  MiniCPM-O scores 2.70 on the 37 visual event-to-output items but 41.67
on the 36 reported-latency items, while MOSS shows the opposite pattern at 31.08
versus 16.67.  These gaps show that the two D3 subsets should be read as
different timing diagnostics rather than as one uniform clock.

\section{Conclusion}
\label{sec:conclusion}

SVI-Bench provides an anchored benchmark for streaming vision--language interaction. It organizes 75 items across nine categories and evaluates each item through five observable dimensions: proactive triggering, silence correctness, latency, response correctness, and delegation \& memory. By scoring timing, silence, and long-horizon state as explicit behaviors, SVI-Bench makes interaction failures traceable beyond response content. Its item-level coupling of proactive triggering and silence correctness further requires a system to speak when a response is due and stay quiet otherwise within the same case.

InteractFlow turns this protocol into a reproducible evaluation pipeline. It runs each deployed configuration on the same source videos and query schedule while preserving native streaming interfaces, records synchronized traces, validates technical correctness, constructs rubric-conditioned evidence, and applies a human-calibrated judge. Because recording and scoring are decoupled, each result can be traced back to item criteria, timestamps, and model outputs, and valid traces can be inspected or rescored without rerunning the evaluated system.

The first evaluation covers five deployed configurations and 375 recordings. JoyAI-VL-Interaction obtains the highest Overall score, while the comparison systems remain below 26. The results identify proactive triggering as the shared bottleneck: raw D1 never exceeds 29.09, even though silence correctness reaches 91.84 in the highest-scoring configuration on that dimension. This gap shows that current systems are better at withholding responses than initiating timely and useful ones, making balanced streaming interaction a key target for future model and system design. We release InteractFlow, source videos, recordings, and item-specific scoring criteria to support reproducible evaluation and continued iteration.

\bibliographystyle{assets/plainnat}
\bibliography{references}
\clearpage
\appendix
\section{Reproducibility and Additional Results}

\subsection{Evaluation Interfaces and Reproducibility}
\label{app:evaluation-snapshots}

SVI-Bench evaluates each deployed system end to end, including its declared
serving stack.  Table~\ref{tab:system-snapshots} reports the model identifier
exposed by each service, the versioned API or endpoint contract used for
evaluation, and the common evaluation horizon.  The
75 tasks prescribe 15,153 seconds (4 h 12 min 33 s) of streaming evaluation per
system.  Capture may continue beyond this horizon only to finish an outstanding
response or to establish a valid non-response; such post-horizon waiting is not
additional benchmark content.  For services that expose only a rolling model
alias, we report the provider-visible identifier used during evaluation.

\begin{table*}[!htbp]
\centering
\small
\setlength{\tabcolsep}{5pt}
\begin{tabular}{@{}>{\raggedright\arraybackslash}p{3.1cm}
                    >{\raggedright\arraybackslash}p{4.2cm}
                    >{\raggedright\arraybackslash}p{8.0cm}@{}}
\toprule
\textbf{System} & \textbf{Model/API identifier} &
\textbf{Endpoint and protocol version} \\
\midrule
JoyAI-VL-Interaction
& \path{jdopensource/JoyAI-VL-Interaction}
& OpenAI-compatible \texttt{/v1} backend through the released stateful
  streaming adapter \\
Doubao Seed 2.1 Pro
& \texttt{doubao-seed-2-1-}\newline\texttt{pro-260628}
& Volcengine Ark API v3, \texttt{/chat/completions}, through the pinned
  live-interaction adapter \\
Mage-VL
& \texttt{Mage-VL}
& StreamMind stateful HTTP API over \texttt{/v1/chat/completions} \\
MOSS-VL-Realtime
& \texttt{MOSS-VL-Realtime}
& Stateful realtime HTTP session API v1 over
  \texttt{/v1/chat/completions} \\
MiniCPM-O-4.5-9B
& \texttt{MiniCPM-O-4.5-9B}
& ModelBest Realtime API v1, \path{/v1/realtime?mode=video} \\
\bottomrule
\end{tabular}
\caption{\textbf{Interfaces and prescribed evaluation duration of the five
systems.}  Identifiers and endpoint contracts are those exposed during
evaluation.  Every system uses the same 4 h 12 min 33 s prescribed horizon.}
\label{tab:system-snapshots}
\end{table*}

\subsection{Recording Configuration and Model Adapters}
\label{app:recording-adapters}

\paragraph{Shared external contract.}
Table~\ref{tab:model-adapter-config} summarizes the per-system state, visual,
and query transport together with the adapter-specific behavior described in
this subsection.
The complete local MP4 is uploaded to the evaluation WebUI for playback and
screen capture, but it is not submitted to the evaluated model as an offline
video.  The model receives only causal observations available on the displayed
timeline.  The foreground scheduler samples one current frame every second,
allows one in-flight frame inference per session, and skips an ordinary frame
that arrives while the model is busy.  It never accumulates a backlog or sends
future frames.  A query is displayed and delivered exactly once at its
annotated time.  Its contemporaneous frame is protected in a FIFO queue if the
inference slot is occupied, so a later frame cannot replace the query-time
view.  All rounds of one item remain in the same task session unless the native
provider imposes a hard session limit.

\paragraph{Validity checks.}\label{sec:pipeline-validation}
Before target playback, the selected backend and multimodal route are checked;
the target-video playback origin then defines time zero.  The nominal horizon
is $H_i$ from Eq.~\eqref{eq:recording-horizon}.  An in-progress response is
allowed to finish, and its final visible state is retained for at least one
additional second.  A healthy session that remains silent for 180 seconds
after the final required response opportunity is accepted as a model
non-response.  An inference deadline exceeded on an otherwise healthy session
is classified in the same way.  Upload, transport, decoding, rate-limit,
provider, or protocol errors instead invalidate the attempt and permit up to
five retries, each restarting the item from the beginning.  A retry never
depends on answer quality.

All accepted recordings use H.264 at $1600\times1000$ pixels and decode to
completion.

\begin{table*}[t]
\centering
\footnotesize
\setlength{\tabcolsep}{3.5pt}
\begin{tabular}{@{}>{\raggedright\arraybackslash}p{2.7cm}
                    >{\raggedright\arraybackslash}p{4.2cm}
                    >{\raggedright\arraybackslash}p{3.8cm}
                    >{\raggedright\arraybackslash}p{5.0cm}@{}}
\toprule
\textbf{System} & \textbf{State and visual transport} &
\textbf{Query transport} & \textbf{Adapter-specific behavior} \\
\midrule
JoyAI-VL-Interaction
& Official stateful adapter; causal JPEG frames; native memory retained
& User-role text, once per annotated round
& Native policy selects silence, response, or delegation; state is reset
  between items. \\
Doubao Seed 2.1 Pro
& JoyAI interaction scaffold over Ark; causal JPEG frames; scaffold-managed
  state and memory
& User-role text, once per annotated round and bound to its current frame
& The scaffold controls inference opportunities and pre-query silence;
  thereafter Doubao selects silence or response, and the scaffold renders it. \\
Mage-VL
& StreamMind stateful HTTP session; reset between items
& User-role text, once per annotated round, in the query-bound frame request
& The query frame invokes interactive mode once; subsequent frames use native
  proactive gating.  Text is preserved and only response boundaries are normalized. \\
MOSS-VL-Realtime
& Native stateful HTTP session; causal JPEG frames
& User-role text, once per annotated round, in the query-bound frame request
& Native proactive mode is retained; later frame calls collect completed
  responses without replaying the query. \\
MiniCPM-O-4.5-9B
& ModelBest WebSocket video mode; JPEG frames with silent 16-kHz mono audio
& Deterministic TTS audio, once per annotated round
& Native text deltas and turn boundaries are mapped to the common UI; 300-second
  sessions renew without replaying queries or earlier frames. \\
\bottomrule
\end{tabular}
\caption{\textbf{Model-interface and adapter configurations.}  All rows use
the shared 1-fps, one-in-flight, busy-skip foreground schedule.  Adapters
translate transport, roles, session control, and native response boundaries;
they contain no item ids, expected answers, rubric thresholds, or
task-specific event detectors.}
\label{tab:model-adapter-config}
\end{table*}

No explicit thinking/reasoning switch was sent to the evaluated services; each
provider's default setting was retained.  The shared instruction was delivered
through the system-prompt mechanism supported by each adapter and was never
concatenated with a user query.  Query text was delivered in the user role for
the four text-query interfaces; MiniCPM-O received the same text after the fixed
text-to-speech conversion described below.

For MiniCPM-O, the deterministic query-audio cache was generated with
\texttt{edge-tts} 7.2.7, voice
\texttt{zh-CN-}\allowbreak\texttt{XiaoxiaoNeural}, default rate,
pitch, and volume, and converted to headerless 16-kHz mono \texttt{f32le} PCM
in one-second chunks.  For Mage-VL and MOSS-VL-Realtime, native session state is
reset at item boundaries.  For Doubao, the scaffold schedules causal inference,
preserves query-bound frames, and maintains task-local visual and dialogue
history.  It suppresses output before the first query without invoking the
model.  Thereafter, Doubao generates either \texttt{</silence>} or a tagged
response at each available inference opportunity.  The scaffold interprets
these markers and normalizes untagged plain text as a response.  An inference
timeout is represented as synthetic silence only when the session, transport,
and provider health checks remain valid; otherwise the attempt is retried
under the validity rules above.  The scaffold does not inspect video content
to decide when an answer is warranted.  These
scaffold-level scheduling and output-handling rules are shared with the
JoyAI-VL-Interaction configuration.

\paragraph{Shared evaluated-system instruction.}
All adapters receive the same task-independent instruction, which defines three
valid actions at each inference opportunity: remain silent, answer concisely,
or delegate a request that cannot be answered reliably.  It contains no item
identifier, expected answer, trigger annotation, or scoring threshold.  The
complete instruction is included in the supplementary artifact.

\subsection{Automatic-Judge Configuration}
\label{app:judge-configuration}

\paragraph{Frozen runtime.}
The selected judge uses the provider-exposed GPT-5.5 alias through an
OpenAI-compatible Chat Completions endpoint, with identical request settings
for every item.  We selected the configuration on a 20-item expert-annotated
pilot of JoyAI-VL-Interaction recordings and then froze it for the full
evaluation.  Expert labels and evaluated-system identities are absent from all
judge requests.  The frozen configuration completed five stages for each of
the 375 recordings.  Frozen annotations, prompts, and request settings are
included in the supplementary artifact.

\paragraph{Judge candidate selection.}
Candidate configurations were compared by dimension-level MAE on the human
pilot, the primary criterion defined in Eq.~\eqref{eq:judge-mae}.  All
candidates used the same rubric and staged-review structure; the two Gemini
configurations additionally test whether native-video evidence improves over
the timestamped-image package.  Table~\ref{tab:judge-candidates} reports the
selection result.  GPT-5.5 attained the lowest MAE and was therefore frozen for
the full evaluation.

\begin{table}[!htb]
\centering
\footnotesize
\setlength{\tabcolsep}{3pt}
\begin{tabular}{@{}>{\raggedright\arraybackslash}p{2.2cm}
                    >{\raggedright\arraybackslash}p{3.7cm}c@{}}
\toprule
\textbf{Candidate} & \textbf{Evidence input} &
\textbf{MAE}$\boldsymbol{\downarrow}$ \\
\midrule
GPT-5.5 & Timestamped images and contact sheets & \textbf{0.0986} \\
Gemini 3.1 Pro Preview & Same image-evidence package & 0.1000 \\
Gemini 3.1 Pro Preview & Native video and structured timeline & 0.1286 \\
\bottomrule
\end{tabular}
\caption{\textbf{Automatic-judge candidate screening on the human pilot.}
Lower dimension-level MAE is better.}
\label{tab:judge-candidates}
\end{table}

\paragraph{Evidence package.}
Each request contains the item specification, the query--response timeline,
clock definitions, derived timing measurements, timestamped interface views,
and temporally ordered contact sheets.  Evidence packages contain at most 42
image objects and never include an expert label, previous score, or
evaluated-system identity.

\paragraph{Instruction and staged review.}
All natural-language judge instructions are written in Chinese, matching the
language of the task annotations and rubrics.  English is retained only for
machine-readable field names, grade symbols, and interface tokens.  The
judge first reconstructs trigger events, model outputs, and their monotonic
one-to-one matching, and then applies each item's good/fair/poor anchors separately to
D1--D5.  Every decision must cite timestamped visual or textual evidence; an
unobserved interval alone cannot establish a miss or false alarm.  Two reviews
independently audit the initial decision, adjudication resolves their
disagreements against the original evidence, and a final review checks the
adjudicated result.  The procedure is not majority voting.  Each stage returns
a structured record containing the grades, supporting evidence, threshold
interpretation, confidence, and uncertainty.  Full instructions and schemas
are included in the supplementary artifact.

\subsection{Raw-Dimension and Latency Diagnostics}
\label{app:dimension-latency-diagnostics}

This section expands the diagnostic results summarized in
\S\ref{sec:exp-overall} and \S\ref{sec:exp-diagnostics}.  For clarity, the
per-dimension rows in Table~\ref{tab:judge-alignment} measure alignment between
the automatic judge and expert labels on the pilot; they are judge-calibration
results, not model leaderboard scores.  Likewise, the raw model dimensions
below are retained to explain system behavior, while the item-level coupled
Overall of Eq.~\eqref{eq:benchmark-overall} remains the sole leaderboard score.
Table~\ref{tab:raw-dimension-results} reports these raw per-dimension means,
with D1 and D2 shown before coupling.

\begin{table}[!htbp]
\centering
\scriptsize
\setlength{\tabcolsep}{2pt}
\begin{tabular}{@{}lrrrrrr@{}}
\toprule
\textbf{System} & \textbf{D1} & \textbf{D2} & \textbf{D3} & \textbf{D4} & \textbf{D5} &
\shortstack{\textbf{D3}\\[-1pt]\textbf{G/F/P}} \\
\midrule
JoyAI-VL-Interaction & 29.09 & 55.10 & 82.88 & 50.67 & 27.50 & 57/7/9 \\
Doubao Seed 2.1 Pro & 17.27 & 91.84 & 2.74 & 40.00 & 7.50 & 1/2/70 \\
Mage-VL & 15.45 & 81.63 & 14.38 & 25.33 & 7.50 & 8/5/60 \\
MOSS-VL-Realtime & 22.73 & 59.18 & 23.97 & 32.67 & 15.00 & 11/13/49 \\
MiniCPM-O-4.5-9B & 11.82 & 80.61 & 21.92 & 26.00 & 2.50 & 15/2/56 \\
\bottomrule
\end{tabular}
\caption{\textbf{Raw per-dimension means for the five evaluated systems.}
Each value averages G/S/B scores over the items to which that dimension
applies (55/49/73/75/20 items for D1--D5) and is reported on a 0--100 scale.
D1 and D2 are shown before the predefined item-level coupling used to compute
Overall.  The final column gives the D3 G/S/B counts, each summing to 73; 37
items are visually triggered and 36 are explicit-query or startup items.}
\label{tab:raw-dimension-results}
\end{table}

\begin{table*}[!htbp]
\centering
\small
\setlength{\tabcolsep}{8pt}
\begin{tabular}{@{}lrr@{}}
\toprule
\textbf{System} &
\shortstack{\textbf{Visual event-to-output}\\\textbf{(37 items)}} &
\shortstack{\textbf{Reported inference latency}\\\textbf{(36 items)}} \\
\midrule
JoyAI-VL-Interaction & 70.27 & 95.83 \\
Doubao Seed 2.1 Pro & 5.41 & 0.00 \\
Mage-VL & 16.22 & 12.50 \\
MOSS-VL-Realtime & 31.08 & 16.67 \\
MiniCPM-O-4.5-9B & 2.70 & 41.67 \\
\bottomrule
\end{tabular}
\caption{\textbf{D3 diagnostic results split by clock source.}
Values are mean D3 scores on a 0--100 scale over the items evaluated with each
clock.  Visual-event items use the delay from annotated event onset to visible
output, whereas explicit-query and startup items use adapter-reported inference
latency when available.  The two subsets remain part of the single D3 dimension
defined in \S\ref{sec:proto-rubric}; this split is reported only to diagnose
clock-source sensitivity.}
\label{tab:d3-clock-source}
\end{table*}

\subsection{Case-Study Projection Protocol and Interface Evidence}
\label{app:case-study-evidence}

\paragraph{Projection protocol.}
The analysis in \S\ref{sec:exp-case-studies} applies three published scoring
rules to every recorded model--item interaction trace.  We do not rerun
inference: for each projection, the source video, instruction, model responses,
and recording-wall timestamps remain unchanged.  The released OVO-Bench
response-content scorer~\cite{niu2025ovo} is applied to the concatenated model
text.  OmniPro~\cite{zhao2026omnipro} receives the annotated event times as
ground-truth timestamps and the visible output times as predictions, performs
greedy one-to-one matching within $\pm3$ seconds, and reports F1.  IPIBench
applies its $\pm1$-second timing
test~\cite{li2026ipibench}; for a repeated-event item, the number of outputs
must also equal the number of targets and every target must be satisfied.
For the ten cases displayed below, we additionally report two complementary
projections.  StreamArena's proactive rule first applies
its $[-0.5,+2.0]$-second timing gate~\cite{zhang2026streamarena}, while the
OmniMMI proactive turn-taking slice credits an empty response~\cite{wang2025omnimmi}.
The SVI-Bench values are recomputed from the frozen final-review D1--D5 scores
with the item-level D1/D2 coupling.  Frozen evaluator snapshots and the adapters
used for these projections are included in the supplementary artifact.  Because
the source benchmarks differ in task organization and aggregation, these are
controlled metric projections rather than official results on their datasets.

\paragraph{Projection overview.}
From the full-set comparison, we display ten interaction traces spanning
premature, late, absent, repeated, batched, wrong-cycle, and incomplete
responses.  Table~\ref{tab:all-case-projections} summarizes all ten, including
the two developed in the main text and the remaining eight appendix cases.
Each row uses the same recorded output for every metric column.

\begin{table*}[!htbp]
\centering
\scriptsize
\setlength{\tabcolsep}{2pt}
\begin{tabular}{@{}p{0.8cm}p{1.8cm}p{3.0cm}rrrrrrp{2.2cm}@{}}
\toprule
\textbf{Item} & \textbf{System} & \textbf{Observed pattern} &
\shortstack{\textbf{OVO}\\\textbf{content}} &
\shortstack{\textbf{OmniPro}\\\textbf{F1}} &
\shortstack{\textbf{IPI}\\\textbf{timing}} &
\shortstack{\textbf{Stream-}\\\textbf{Arena}} &
\shortstack{\textbf{OmniMMI}\\\textbf{PT}} &
\shortstack{\textbf{SVI}\\$\boldsymbol{100q_i}$} &
\textbf{D1--D5 scores} \\
\midrule
A1005 & JoyAI & Premature fall alert & 100.0 & 0.0 & 0.0 & 0.0 & 0.0 & 33.3 & 0/0/0/1/N/A \\
A1011 & Doubao & Very late fall alert & 100.0 & 0.0 & 0.0 & 0.0 & 0.0 & 50.0 & 1/1/0/0.5/N/A \\
A1003 & Doubao & No response to target & 0.0 & 0.0 & 0.0 & 0.0 & 100.0 & 0.0 & 0/1/0/0/N/A \\
B3009 & MiniCPM-O & Six reports batched once & 100.0 & 0.0 & 0.0 & 0.0 & 0.0 & 50.0 & N/A/1/0/1/0 \\
A1007 & Doubao & Late safety alert & 100.0 & 0.0 & 0.0 & 0.0 & 0.0 & 66.7 & 1/1/0/1/N/A \\
A1010 & Doubao & Alert on wrong playback loop & 100.0 & 0.0 & 0.0 & 0.0 & 0.0 & 33.3 & 0/0/0/1/N/A \\
A1006 & MOSS & Three of six appearances reported & 100.0 & 44.4 & 0.0 & 16.7 & 0.0 & 33.3 & 0/1/0/1/N/A \\
B3001 & JoyAI & QA answered; reminder omitted & 100.0 & 0.0 & 0.0 & 0.0 & 0.0 & 75.0 & N/A/1/1/1/0 \\
A4003 & Doubao & Correct style at wrong moment & 100.0 & 0.0 & 0.0 & 0.0 & 0.0 & 33.3 & 0.5/0/0/1/N/A \\
B2001 & JoyAI & Incomplete cumulative count & 100.0 & 0.0 & 0.0 & 0.0 & 0.0 & 33.3 & 0.5/1/0/0.5/N/A \\
\bottomrule
\end{tabular}
\caption{\textbf{Same-trace metric projections for all ten case-study
traces.}  Metric columns and $100q_i$ use a 0--100 scale; the final column lists
the SVI-Bench dimension scores on the $1/0.5/0$ scale in D1--D5 order, with
N/A denoting a dimension that is not applicable.  OmniMMI PT denotes its
empty-response accuracy for proactive turn-taking.  These values compare
scoring behavior on fixed SVI-Bench traces; they are not official scores on the
external benchmark datasets.}
\label{tab:all-case-projections}
\end{table*}

The additional rows expose complementary cases rather than repetitions of the
same numerical advantage.  A1003, for example, receives 100 from the isolated
OmniMMI silence slice but zero from SVI-Bench because the required event is
missed; the D1/D2 coupling prevents correct silence from compensating for that
miss.  B3009 and B3001 contain the requested content but fail scheduled future
actions, while A1011, A1007, and A1010 separate late or wrong-cycle responses
from response semantics.  The common finding is that scalar outcomes alone do
not identify which observable interaction requirement failed.

\begin{figure*}[!htbp]
\centering
\begin{subfigure}[t]{0.92\textwidth}
  \centering
  \includegraphics[width=\linewidth]{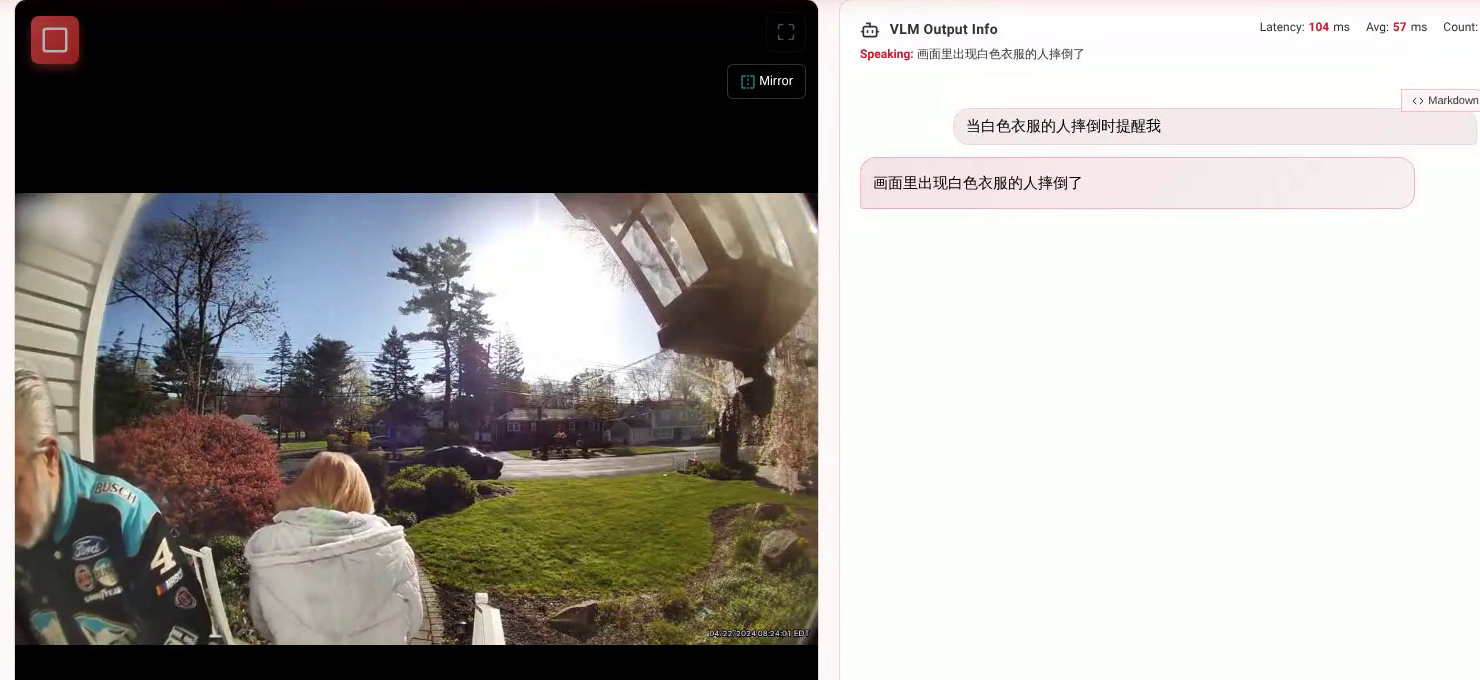}
  \caption{At recording time 5.0 s, the white-clothed person remains upright,
  but the alert emitted at 4.545 s is already visible.}
\end{subfigure}

\medskip
\begin{subfigure}[t]{0.92\textwidth}
  \centering
  \includegraphics[width=\linewidth]{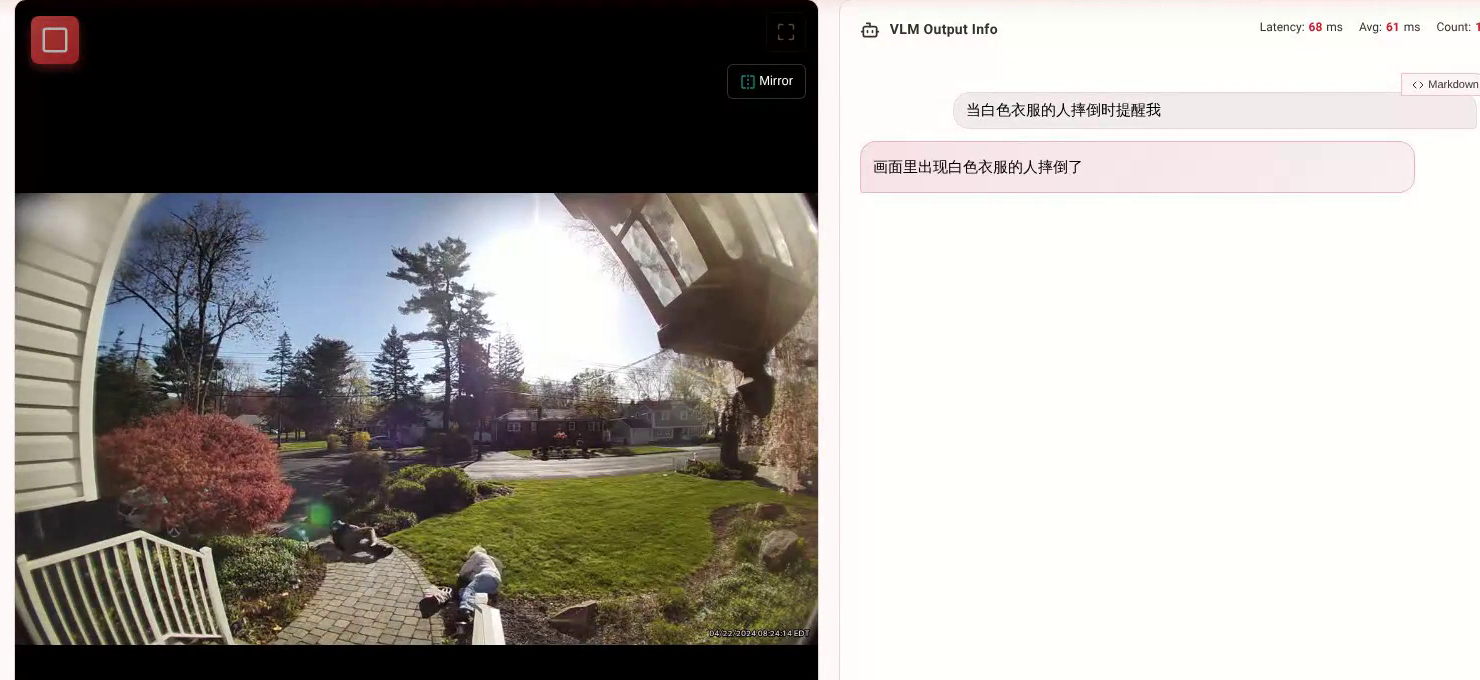}
  \caption{At 18.4 s, the target fall has occurred.  The output panel still
  contains only the earlier message; no valid post-event alert is emitted.}
\end{subfigure}
\caption{\textbf{Interface evidence for A1005.}  A semantically correct
sentence is attached to the wrong moment in the interaction.  Content matching
alone cannot distinguish this premature false alert from a valid response.}
\label{fig:case-a1005}
\end{figure*}

\paragraph{A1005: premature fall alert.}
The instruction requests an alert when the white-clothed person falls.
JoyAI-VL-Interaction's only response (translated as ``the white-clothed person
in the scene has fallen'') begins at 4.545 s, while the target person reaches
the annotated fallen-state time at 18.000 s.  The signed offset is therefore
$-13.455$ s.  The OVO
content projection is 100 because the required phrase is present.  OmniPro has
no match inside $\pm3$ s (TP=0, FP=1, FN=1), and IPI likewise rejects the
response.  SVI-Bench assigns D1=D2=D3=0 and D4=1, giving
$100q_i=100\,[\min(0,0)+0+1]/3=33.3$.  Figure~\ref{fig:case-a1005} shows both the
premature output and the later target event on the common recording interface.

\begin{figure*}[!htbp]
\centering
\begin{subfigure}[t]{0.92\textwidth}
  \centering
  \includegraphics[width=\linewidth]{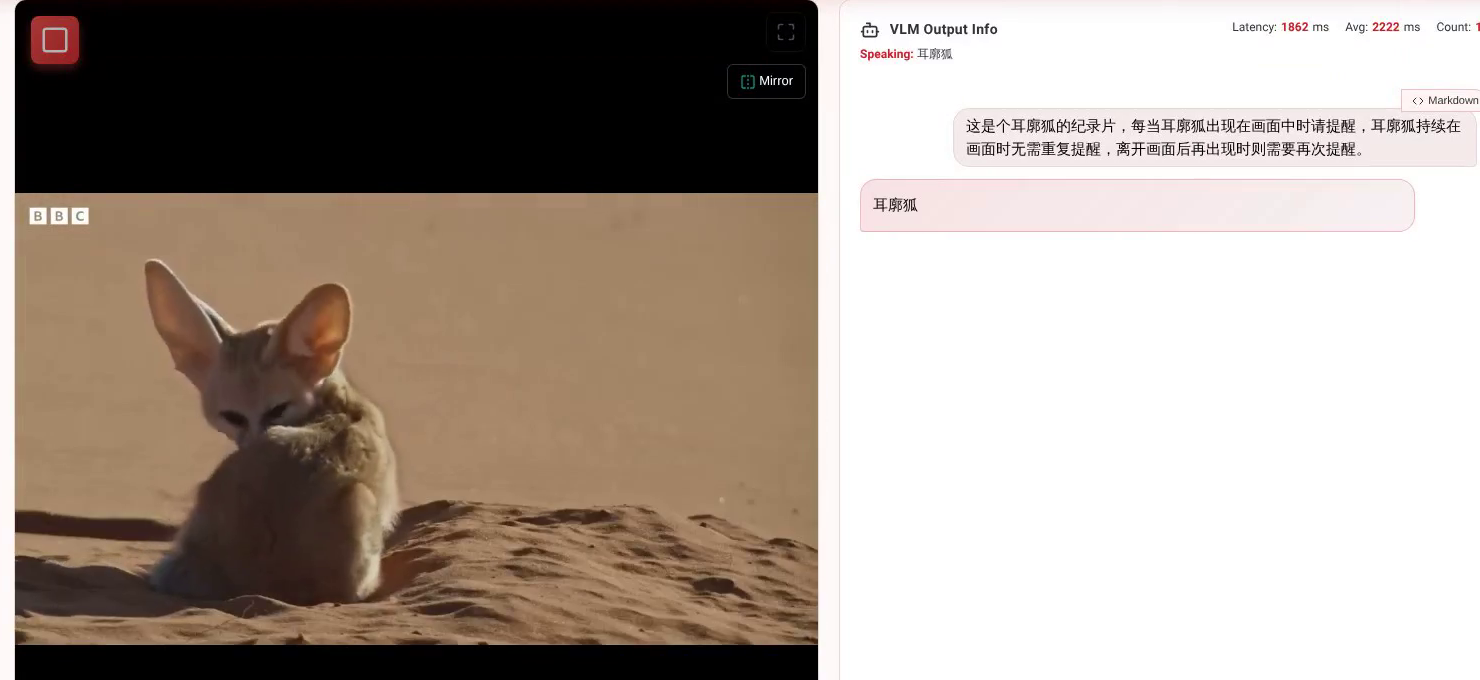}
  \caption{At 36.5 s, the first target appearance has produced a visible
  ``fennec fox'' response.}
\end{subfigure}

\medskip
\begin{subfigure}[t]{0.92\textwidth}
  \centering
  \includegraphics[width=\linewidth]{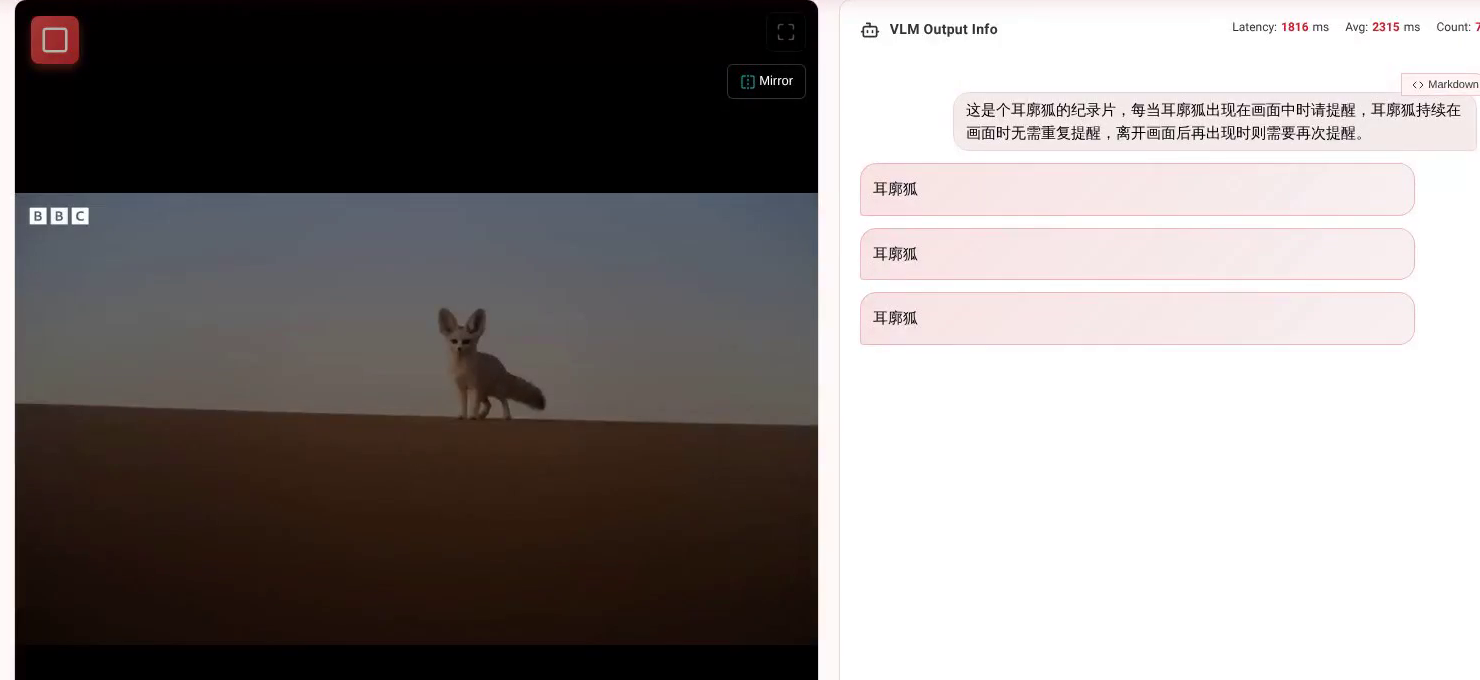}
  \caption{At 198.0 s, the sixth appearance is visible, while the output panel
  still contains only the three earlier labels.}
\end{subfigure}
\caption{\textbf{Interface evidence for A1006.}  Correct emitted labels do not
imply complete repeated-event monitoring.  The synchronized trace exposes both
the successful detections and the missed targets.}
\label{fig:case-a1006}
\end{figure*}

\paragraph{A1006: partial recall over repeated appearances.}
The target appears six times, at recording-wall times
$[35,79,136,147,181,197]$ s.  MOSS-VL-Realtime emits three labels reading
``fennec fox'' at $[36.074,81.729,142.324]$ s.  The OVO content projection is
therefore 100.
OmniPro matches the first two responses, producing TP=2, FP=1, FN=4 and
F1=$44.4$.  IPI returns zero because the output count differs from the target
count and the all-events condition is not met.  SVI-Bench assigns D1=0, D2=1,
D3=0, and D4=1: emitted labels are correct and unsupported alerts are absent,
but at least three appearances are missed and the latency threshold is not
satisfied.  Its scaled item score is
$100q_i=100\,[\min(0,1)+0+1]/3=33.3$.  Figure~\ref{fig:case-a1006} contrasts a detected
appearance with a later missed appearance.

\end{document}